# Generative sampling with physics scoring reconstructs non-canonical glue interfaces and predicts degrader resistance

**Michele Ronco**[1,*]

[1]ALLKURE ETS, Italy [*]Correspondence: Michele Ronco (info@allkure.org) | ORCID: 0000-0002-2160-2452

## Abstract

Molecular glue degraders eliminate disease-driving proteins by inducing E3 ligase–target contacts, increasingly through non-canonical surfaces lacking recognizable degron motifs. Characterizing such interfaces still depends on solving an experimental ternary structure, and all-atom co-folding has proved unreliable on molecular glues. Here we pair restrained surface sampling in a generative conformational emulator with explicit-solvent atomistic physics to reconstruct non-canonical interfaces, and to predict which substitutions break them, from sequence and drug chemistry alone. Across ten recent multi-E3 complexes, co-folding hallucinates canonical interfaces (ipTM $> 0.90$ even on misposed or alanine-ablated complexes), whereas minimally restrained generative sampling recovers nine of ten and reaches CAPRI Medium accuracy on eight. On the clinical ALK degrader complex 9XZG it rebuilds the ternary interface to DockQ $= 0.776$ without experimental coordinates, capturing the induced-fit ALK Y1385 flip to within 0.75 Å. Because generative geometry can neither sense cooperativity nor rank candidate surfaces, explicit-solvent free-energy decomposition supplies the physical filter, reproducing experimental TKI-mutant tolerance (ALK G1202R) and kinome selectivity (ROS1, NTRK1/TRKA). Applied prospectively ahead of Phase 1/2 clinical resistance readouts for TRI-611 (NCT07491497), it predicts that on-target degron resistance arises predominantly by disrupting the induced CRBN–ALK neo-interface (81–94%, consistent under 0.15 M ionic-strength rescoring), prioritizing ALK R1382G and R1382K (FDR $< 0.05$) alongside suggestive ALK Y1385H, ALK R1360Q, and CRBN D149N.

## Introduction

Molecular glue degraders reprogram E3 ubiquitin ligases to recruit and eliminate disease-driving proteins that lack classical ligandable pockets [1–4]. First-generation immunomodulatory imide drugs established a motif-centric view of cereblon (CRBN) recruitment built on β-hairpin glycine loops (G-loops) [5] and $C_2H_2$ zinc fingers [6], which structural biology between 2024 and 2026 has decisively overturned: recent ternary structures reveal recruitment through SH3 surface mimicry in VAV1 (9NFR [10]), a degron-independent surface tyrosine in KAT2A (10DW [11]), the CDK2 αC-helix (23SR [12]), the HuR RRM1 β-hairpin (9W2F [13]), the NEK7 N-lobe G-loop (9H59 [14]), and a C-lobe turn-helix in anaplastic lymphoma kinase (ALK) engaged by the clinical-stage degrader TRI-611 (9XZG, Conery *et al.*, *Nature* 658:241–249, 2026 [9]), alongside non-CRBN glues acting through VHL (8VL9 [15]) and KBTBD4 (9GGN [16]). In *ALK*-rearranged lung cancer, sequential ATP-competitive tyrosine kinase inhibitors (TKIs) inevitably select for solvent-front and compound active-site resistance mutations led by G1202R [19,20], motivating the Phase 1/2 clinical entry of TRI-611 (NCT07491497) as a new therapeutic modality [3,9,21]. As molecular glues advance clinically, anticipating acquired resistance across both neosubstrates and E3 ligases [8] has become an urgent translational priority.

Yet characterizing a non-canonical glue interface remains gated by experimental structure determination. Once cellular degradation is observed, pinpointing which surface is recruited—and which somatic mutations break recruitment—still requires solving a ternary cryo-EM or X-ray structure. Deep-learning co-folding has transformed static structure prediction [22,23], but glue recruitment lies past the single-structure frontier [24]: ternary assembly depends on induced-fit side-chain remodeling, weak protein–protein cooperativity, and small-molecule free energy rather than co-evolutionary conservation [25,26]. Benchmarks accordingly show that AlphaFold 3 [23] and Boltz-2 [34] struggle on novel glues, recovering only 32.9% of glue contacts in MGBench [28] while emitting high interface confidence (ipTM) at 9–15 Å interface error [29]. Existing computational routes broaden co-folding sampling [30], catalog known ternary interactomes [31], match targets against known recognition surfaces [10,32], or score compounds on an interface already solved [33]. In parallel, work on monomeric protein stability has shown that generative conformational emulators such as BioEmu [35] sample physically informative ensembles whose own readouts fail to resolve energetic differences, whereas rescoring those same conformations with an external energy function recovers thermodynamic resolution without retraining [36].

Here we show that decoupling generative conformational exploration from explicit-solvent atomistic physics reconstructs non-canonical glue interfaces, and predicts which substitutions break them, without experimental ternary coordinates. We evaluate the approach across ten post-cutoff multi-E3 complexes, pairing restrained surface sampling in BioEmu-2 [37] with explicit-solvent OpenMM 8 + OpenFF 2.2 molecular dynamics (MD) and MM/GBSA bridge decomposition [38–43], benchmarked against Boltz-2 [34] and restrained rigid-body docking. Reciprocal negative controls show that neither layer suffices alone: BioEmu-2 escapes co-folding prior lock-in and enforces enantioselective CRBN-pocket recognition of the crystallographic (3S) enantiomer, while explicit-solvent physics supplies the thermodynamic filter that ranks candidate surfaces, captures interfacial cooperativity across *in silico* alanine-scan ablations, and reproduces experimentally validated TKI-mutant tolerance (ALK G1202R) and kinome selectivity (ROS1, `NTRK1/TRKA`). We then deploy the simulator prospectively ahead of Phase 1/2 clinical resistance and ctDNA readouts for NCT07491497 across 15 *ALK* and *CRBN* variants (n = 3 independent replicates each), predicting that among on-target degron-mutational routes—complementing bypass pathways such as MET overexpression [9]—resistance arises predominantly from the induced CRBN–ALK neo-interface rather than direct steric clash with the drug.

## Results

### Zero-crystal sampling reconstructs atomic-resolution non-canonical interfaces

To test whether generative conformational sampling can recover non-canonical molecular glue complexes without experimental ternary templates, we paired surface partitioning with minimally restrained sampling in BioEmu-2 (bioemu2-preview [37]) and compared the resulting models against experimental cryo-EM and X-ray ground truth (**Fig. 1**, **Table 1**). Starting exclusively from target sequences and canonical SMILES strings, exposed surface Cα atoms of each blind predicted target monomer were partitioned by greedy farthest-point sampling ($R_{\text{cover}}$ = 17.0 Å) into 3–12 non-overlapping patches; for 9XZG alone the five candidate surfaces were enumerated anatomically (Methods; automated blind FPS on the ALK monomer also places a patch center within the 1375–1395 turn-helix). Each patch center was paired with a single 12.0 Å distance restraint to the E3 pocket anchor (CRBN H353 or KBTBD4 T355), enabling coarse surface exploration without imposing interface orientation or side-chain packing.

Across three structurally unrelated non-canonical CRBN complexes released in 2025–2026, zero-crystal BioEmu-2 recovered CAPRI Medium-accuracy ternary interfaces passing `22/22` PoseBusters (v0.6.5, config="dock" [45,46]) physicality checks on the exact reported frames (**Fig. 1**, **Table 1**). On the clinical ALK degrader complex 9XZG (CRBN–TRI-611–ALK [9], whose cooperative ternary assembly exhibits $K_{\text{d}}$ = 160 ± 19 nM versus binary $K_{\text{d}}$ = 460 ± 140 nM over a 694 $Å^2$ interface with no measurable binary TRI-611–ALK or ALK–CRBN affinity; **Fig. 1a,b**), BioEmu-2 reached DockQ = 0.776 (ALK Cα RMSD 2.55 Å, heavy-atom TRI-611 RMSD = 2.15 Å, centroid shift 1.01 Å), positioning the ALK C-lobe turn-helix directly against the composite CRBN–TRI-611 surface. At atomic resolution (**Fig. 1b**), the zero-crystal model captured the induced-fit side-chain flip of ALK Y1385 (0.745 Å heavy-atom RMSD to cryo-EM 9XZG) for π-stacking against the TRI-611 oxadiazole and H-bonding to CRBN E377 (3.19 Å in 9XZG), the ALK R1382–CRBN D149 Lon-domain salt bridge (2.55 Å), the bifurcated ALK D1389 H-bond to both CRBN H353 (2.66 Å) and CRBN N351 (3.36 Å, highlighted in Conery *et al.* Fig. 2c [9]), and the peripheral Lon contact `ALK R1360–CRBN F102/I152` (`25/37` native inter-chain contacts recovered at 96.2% precision; **Extended Data Fig. 1**). The identical zero-crystal workflow reconstructed the surface-tyrosine interface of KAT2A (10DW [11]; DockQ = 0.541, lig RMSD = 1.81 Å, `20/20` Acceptable samples; **Fig. 1c**) and the SH3 surface-mimicry interface of VAV1 (9NFR [10]; DockQ = 0.501, ligand centroid shift 2.14 Å, `15/20` Acceptable samples; **Fig. 1d**).

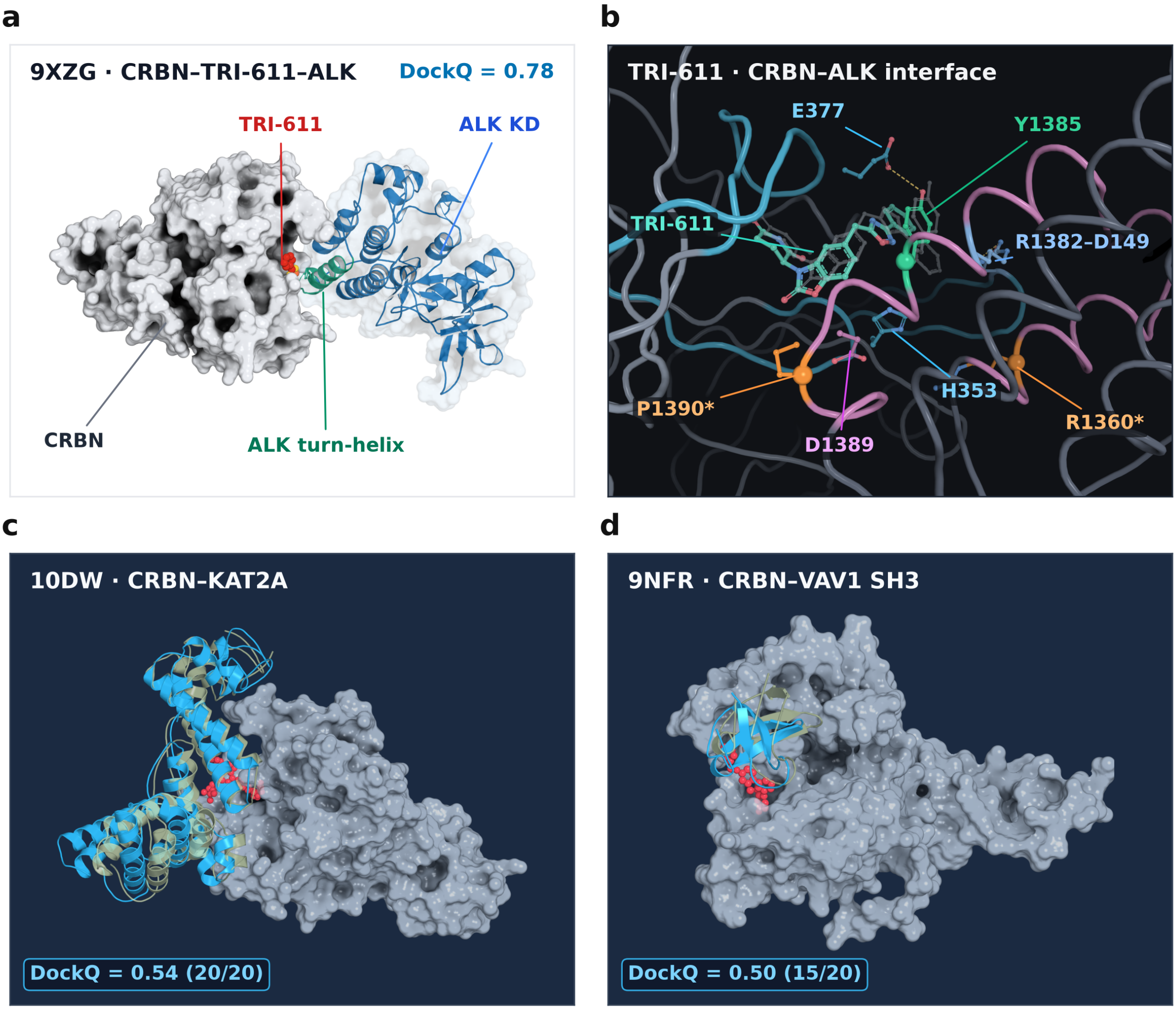

**Figure 1 | Zero-crystal BioEmu-2 reconstructs atomic-resolution non-canonical molecular glue interfaces.** **a**, Clay ambient-occlusion rendering of zero-crystal BioEmu-2 9XZG (`C01 fr4/20`, DockQ = 0.776, ALK Cα RMSD 2.55 Å, TRI-611 RMSD = 2.15 Å, centroid 1.01 Å, PoseBusters `22/22`): CRBN E3 ligase (white surface), TRI-611 (3S) (red spheres/sticks), and ALK kinase domain (cobalt cartoon with translucent surface; C-lobe turn-helix degron in emerald) superposed on cryo-EM 9XZG ALK (gray ghost ribbon). **b**, Dark-mode atomic close-up of the CRBN–TRI-611–ALK interface comparing zero-crystal BioEmu-2 (colored) against cryo-EM 9XZG (translucent gray sticks for TRI-611 and Y1385): mint TRI-611 (3S), induced-fit emerald ALK Y1385 (0.745 Å to cryo-EM) H-bonded (dashed gold) to cyan CRBN E377, sky-blue Lon salt bridge R1382–D149 (100% MD occupancy), CRBN H353 / ALK D1389, and warm-amber prospective clinical methyl-CpG hotspots (P1390*, R1360*). **c**,**d**, Frosted-surface CRBN overlays of zero-crystal BioEmu-2 (cyan cartoon) against experimental structures (sage cartoon) and glues (coral spheres/sticks) for 10DW CRBN–KAT2A (`deep20 fr8/20`, DockQ = 0.541, lig RMSD = 1.81 Å, `20/20` hits, PoseBusters `22/22`, **c**) and 9NFR CRBN–VAV1 SH3 (`deep20 fr0/20`, DockQ = 0.501, centroid 2.14 Å, `15/20` hits, PoseBusters `22/22`, **d**).

## Co-folding locks non-canonical glues onto canonical motifs with miscalibrated confidence

We systematically compared blind Boltz-2 [34], blind BioEmu-2 [37], contact-steered Boltz-2 (`--use_potentials`, four target residues plus one E3 anchor), and single-contact BioEmu-2 across ten ternary molecular glue structures released after Boltz-2's 2023-06-01 training cutoff (2024-03-13 to 2026-08-19, 2.50–3.40 Å resolution; CRBN, VHL, and KBTBD4; **Fig. 2a**, **Table 1**). Every structural and physicality metric in **Table 1** (DockQ, ligand RMSD, centroid shift, CRBN hinge distance, and PoseBusters) is computed on the exact same indexed frame per row. Candidate surfaces were generated blind by farthest-point sampling for every multi-patch target except 9XZG, whose five surfaces were enumerated anatomically (Methods); we therefore report the benchmark both over all ten targets and excluding 9XZG.

Under blind prediction, canonical or in-distribution complexes (8TZX WIZ zinc finger [17], 11MR HBS1L G-loop with TNG-4857 [18], 8VL9 VHL–CDO1 [15], and 9W2F HuR RRM1 [13]) were solved to Medium accuracy by at least one model (**Table 1**). Across the remaining six targets (9H59, 9XZG, 10DW, 9NFR, 23SR, and 9GGN), blind Boltz-2 produced `0/6` Medium models (only borderline Acceptable 10DW at 0.263). Crucially, blind BioEmu-2 failed (DockQ $< 0.23$) on six of ten targets overall—9W2F (0.159), 9H59 (0.007), 9XZG (0.034), 9NFR (0.011), 23SR (0.140), and 9GGN (0.018), reaching Acceptable only on 10DW (0.361) among the non-canonical cohort—directly arguing against simple structural memorization despite bioemu2-preview lacking an explicitly published PDB cutoff date.

Confirming and extending recent confidence-calibration audits [29], Boltz-2 did not merely fail on non-canonical targets—it hallucinated canonical binding modes with misleadingly high confidence (**Fig. 2b**). On 9XZG, blind Boltz-2 forced ALK onto a spurious P+1/A-loop contact on `10/10` samples (DockQ = 0.039, `0/37` native contacts; **Extended Data Fig. 1a**) at mean ipTM = 0.917 ($n = 5$), and emitted similarly high confidence (ipTM = 0.931, DockQ = 0.039; untested for significance across seeds) even after *in silico* alanine ablation of the key Y1385 π-stacking anchor (ALK Y1385A). False confidence (ipTM = 0.81–0.94, DockQ $< 0.15$) persisted even under four-contact steering on 9XZG, 9NFR, and 23SR.

Adding spatial restraints exposed a sharp architectural divide between co-folding and conformational emulation (**Fig. 2a**, **Table 1**). Across the four non-canonical CRBN complexes (9XZG, 10DW, 9NFR, and 23SR), contact-steered Boltz-2 yielded `0/4` Medium targets (`0/40` samples) and only `1/4` Acceptable target (`2/40 = 5.0%` samples: 10DW 0.278 with 5.20 Å ligand displacement). By contrast, single-contact BioEmu-2 recovered `4/4` Acceptable and `3/4` Medium targets (descriptive per-sample yields `52/95 = 54.7%` Acceptable, `9/95 = 9.5%` Medium), including 9NFR (55 aa, showing that target size does not explain Boltz-2 failure) and Acceptable recovery on the CDK2 αC-helix complex 23SR (DockQ = 0.264). Across all ten paired targets, single-contact BioEmu-2 significantly outperformed both blind Boltz-2 (two-sided paired Wilcoxon $p = 0.0195$; target-level Fisher Medium `8/10` vs. `2/10`, $p = 0.023$) and contact-steered Boltz-2 (paired Wilcoxon $p = 0.0488$; Medium `8/10` vs. `3/10`, $p = 0.070$).

To confirm that the single 12.0 Å restraint is insufficient without flexible generative packing, we evaluated 4,000 clash-filtered $SO(3)$ rigid-body docking trials per target under the identical single restraint. Even when supplied with holo crystal monomers, restrained rigid-body docking achieved `0/604` (0.0%) CAPRI Medium poses and only 3.6% Acceptable poses (9XZG apo ALK: 2.1% Acceptable, max 0.284; 9XZG/10DW/9NFR holo: 3.4–4.9%, max 0.367–0.465), compared with 71.4% Acceptable and 15.7% Medium for BioEmu-2 across the same three deep patches. Although DDB1 was omitted during modeling, all eight CRBN BioEmu-2 models adopted the closed hinge conformation (d(Cα D149, Cα E377) = 14.8–18.7 Å vs. experimental DDB1-bound closed CRBN 15.6–19.6 Å; **Table 1**). Conversely, neither steered Boltz-2 (0.040) nor BioEmu-2 (0.103) rescued the KBTBD4–UM171–HDAC2 complex 9GGN, where UM171 drifted 16.71 Å outside the Kelch pocket despite passing `22/22` ligand geometry checks. Across all ten complexes (**Fig. 2c**), single-frame E3-pocket anchoring (ligand centroid shift $< 3.0$ Å) separated all `9/9` rescued complexes (0.54–2.31 Å) from the 9GGN boundary failure (16.71 Å), motivating Stage-0 pocket anchoring as an empirical applicability criterion for prospective testing (with a single negative case precluding false-positive rate estimation).

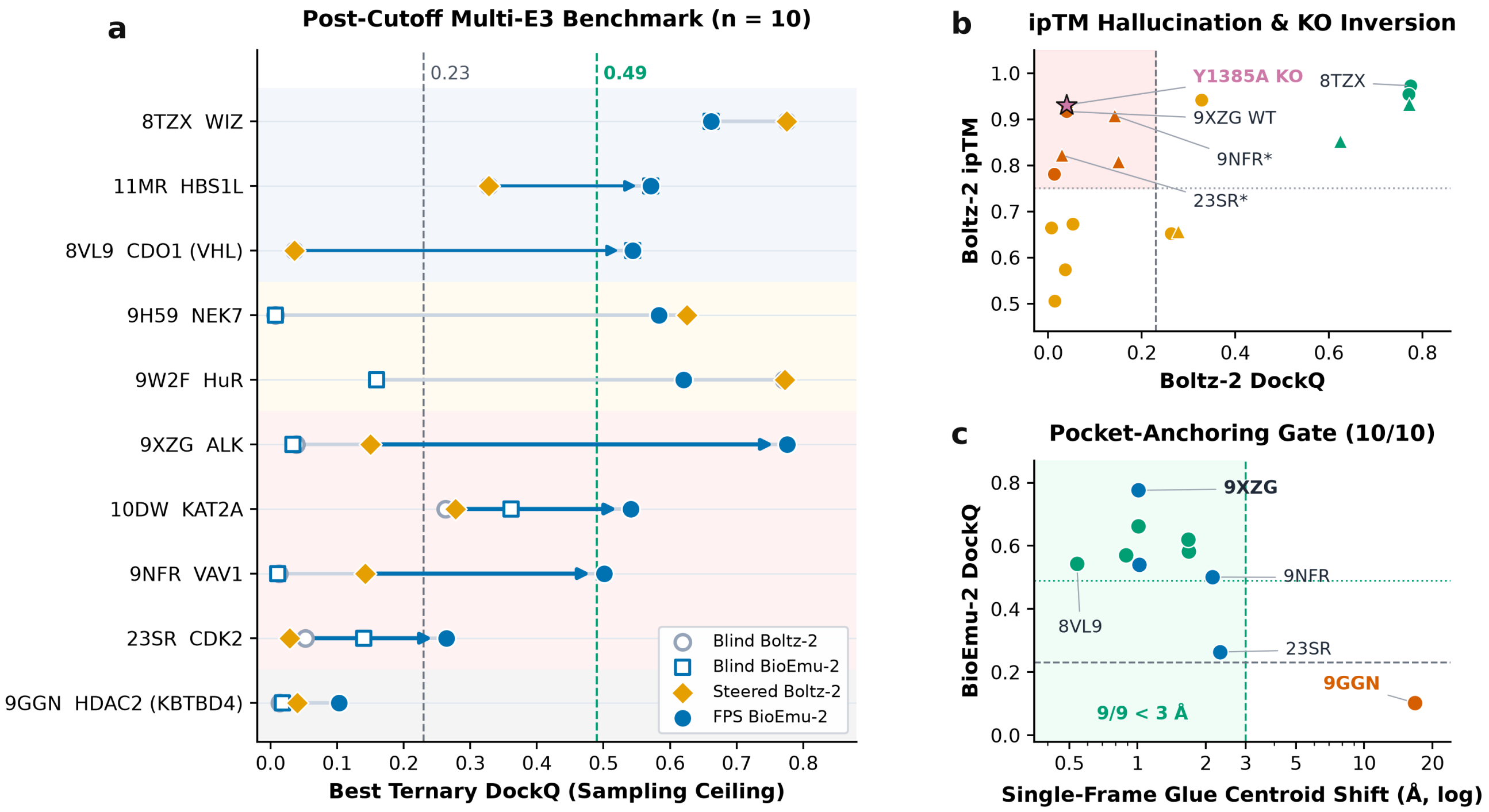

**Figure 2 | Post-cutoff multi-E3 benchmark, Boltz-2 miscalibrated ipTM, and empirical Stage-0 E3-pocket anchoring criterion.** **a**, Connected dumbbell comparison of best ternary DockQ across ten 2024–2026 complexes (CRBN, VHL, KBTBD4), showing blind Boltz-2 (n = 5, open gray circles), blind BioEmu-2 (n = 10, open blue squares; failing blind < 0.23 on 9W2F, 9H59, 9XZG, 9NFR, 23SR, and 9GGN), contact-steered Boltz-2 (n = 10 on non-canonical targets, amber diamonds), and single-contact FPS BioEmu-2 (solid blue circles; paired target-level Wilcoxon $p = 0.0195$ vs. blind Boltz-2, $p = 0.0488$ vs. steered Boltz-2). Dashed lines mark CAPRI Acceptable (0.23) and Medium (0.49) thresholds. **b**, Boltz-2 mean ipTM versus true DockQ across blind (circles) and contact-steered (*, triangles) models; pink shading marks false confidence (ipTM > 0.75, DockQ < 0.23), highlighting *in silico* anchor ablation ALK Y1385A (magenta star, ipTM = 0.931) alongside wild-type 9XZG (0.917, DockQ = 0.039). **c**, Single-frame E3-pocket ligand centroid shift (log scale, $10/10$ complexes) versus BioEmu-2 DockQ. Anchoring < 3.0 Å (green shading) separates all $9/9$ rescued complexes (0.54–2.31 Å) from the 9GGN boundary failure (16.71 Å), motivating Stage-0 anchoring as an empirical applicability criterion for prospective testing.

## Generative geometry alone cannot sense drug cooperativity or rank competing patches

On 9XZG, BioEmu-2 induced the native Y1385 side-chain flip exclusively on productive turn-helix hits ($5/5$ Stage-1 hits vs. $0/40$ decoy-patch frames; **Fig. 3a**), whereas monomeric ALK remained unflipped in 98% ($98/100$) of equilibrium apo frames and 98–99% of frames bound to ATP-site TKIs (lorlatinib, neladalkib, alectinib; Fisher $p = 1.0$).

Two explicit null controls nevertheless demonstrated that generative conformational geometry cannot stand alone as a predictive simulator (**Fig. 3b,c**). First, under a native-anchored single H353 ↔ E1384 specificity-control restraint (**Fig. 3b**), BioEmu-2 packed WT + NoGlue (DockQ max = 0.658, $10/10 \geq 0.23$), the non-crystallographic TRI-611 (3R) antipode (0.596, $4/10$), and *in silico* alanine-scan ablations Y1385A (0.864, $9/10$) and D1389A (0.834, $10/10$) into native-like geometries, with only R1382A depressing geometric hit rate ($2/10$). Once steered near a shape-complementary patch, generative geometry does not measure drug-driven cooperativity. Second, propagating all 50 Stage-1 9XZG poses (P1–P5, 3 × 1 µs unconstrained bioemu2 propagate trajectories per pose, 150 µs total; **Fig. 3c**, **Extended Data Table 1**) failed to identify native patch P4. Instead, the canonical N-lobe G-loop decoy P1 (DockQ = 0.022) falsely ranked #1 by both patch-mean (6.33 Å) and best-frame (3.38 Å) drift, with no positive correlation between stability and native accuracy (Spearman $r = -0.192$, $p = 0.18$ for −drift; $r = +0.146$, $p = 0.31$ for contact retention). Because neural dynamics inherits the canonical structural prior, an independent physical energy function is required.

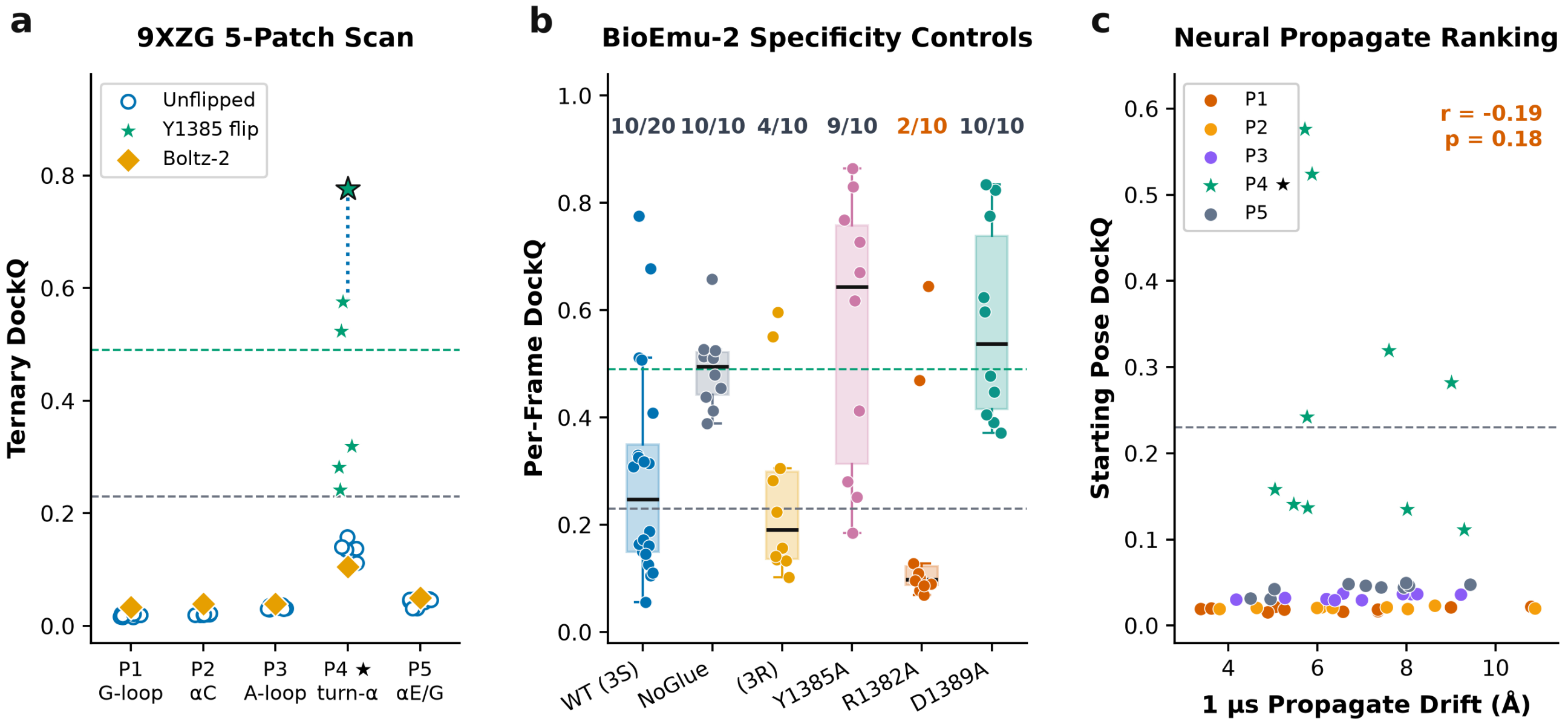

**Figure 3 | Two null controls prove generative geometry alone cannot sense cooperativity or rank patches.** **a**, Per-frame DockQ across all five unbiased 9XZG surface patches (P1–P5, n = 10 BioEmu-2 frames/patch; hollow blue circles = unflipped Y1385, emerald stars = induced-fit flipped Y1385, 5/5 hits vs. 0/40 decoys; outlined star = n = 20 deep sampling reaching 0.776 on native P4) contrasted with contact-steered Boltz-2 (amber diamonds). **b**, BioEmu-2 specificity controls under a native-anchored single H353 ↔ E1384 restraint (WT (3S), NoGlue, non-crystallographic (3R), and *in silico* alanine-scan ablations Y1385A, R1382A, D1389A; hit rates ≥ 0.23 above each arm), showing native-like geometric packing of NoGlue, Y1385A, and D1389A. **c**, Neural bioemu2 propagate ranking null control: starting DockQ versus 1 µs interface drift across all 50 9XZG poses (150 µs total), showing zero rank correlation (Spearman $r$ = -0.19, $p$ = 0.18) and false #1 ranking of G-loop decoy P1.

## Explicit-solvent physics ranks degron patches and probes interfacial cooperativity across replicates

To replace neural scoring with atomistic physics, we selected the single highest glue-burial BioEmu-2 frame per patch blindly (t = 0 ligand–target contacts ≤ 4.5 Å), transferred it directly into explicit-solvent OpenMM 8 + OpenFF 2.2 MD (AMBER14SB + OpenFF 2.2.0 NAGL AM1-BCC + TIP3P + 0.15 M NaCl + tetrahedral $CYM_4$–$Zn^{2+}$), and evaluated periodic-boundary-unwrapped, ligand-inclusive MM/GBSA interaction energies partitioned into protein–protein and direct glue-bridge terms:

$$\Delta G_{\text{ternary}} = \Delta G_{\text{pp}} + \Delta G_{\text{bridge}}$$

where $\Delta G_{\text{bridge}} = \Delta G(\text{E3+glue, target}) - \Delta G(\text{E3, target})$ isolates direct small-molecule bridging (**Fig. 4**, **Extended Data Tables 2–4**).

Explicit-solvent MD was executed on three multi-patch non-canonical targets (9XZG, 10DW, and 9NFR; a prepared 9W2F folder was not executed, see Methods), and we report both $\Delta G_{\text{bridge}}$ and total $\Delta G_{\text{ternary}}$ for every patch (**Fig. 4a–c**, **Extended Data Tables 2,3**). Because the five 9XZG surfaces were enumerated anatomically after publication of the experimental structure (Methods), 9XZG is excluded from the blind localisation statistic and treated as a template-free reconstruction and within-target discrimination benchmark; cross-patch localisation therefore rests on the two targets whose candidate surfaces were generated and selected blind (10DW and 9NFR). On both blind targets, ranking by $\Delta G_{\text{bridge}}$ placed a native degron patch #1: FPS09 on 10DW (-26.1 vs. −23.3 kcal/mol for decoy FPS01, margin 2.8 kcal/mol, lowest drift 4.3 Å) and FPS02 on 9NFR (-12.0 vs. −10.7 kcal/mol, margin 1.3 kcal/mol). Total $\Delta G_{\text{ternary}}$ placed a native patch #1 on 10DW (FPS03 -52.9, FPS09 -38.8) but failed on 9NFR, ranking non-native FPS01 (-37.4) ahead of native FPS02 (−31.6 kcal/mol). Given two native patches among the four 10DW patches carried to MD (from twelve generated by blind burial filtering) and one of three on 9NFR, the joint random Top-1 probability across the two blind MD panels is $2/4 \times 1/3 = 1/6$ (16.7%); the upstream blind burial filter that reduced 10DW from twelve patches to four is itself part of the pipeline and its enrichment is not quantified here. On 9XZG (all 5/5 anatomical surface patches, 2 independent replicates: 3 ns + 6 ns), native P4 turn-helix ranked #1/5 independently in both replicates on both metrics (2-rep mean $\Delta G_{\text{ternary}}$ = -55.1 kcal/mol, $\Delta G_{\text{bridge}}$ =

-18.5), while bioemu2 propagate's #1 G-loop decoy P1 collapsed (`−8.5 kcal/mol`, repulsive $\Delta G_{\text{pp}}$ = +2.1, 11.7 Å drift) and Boltz-2's ipTM = 0.94 A-loop decoy P3 trailed at `−30.2 kcal/mol`—a strong within-target discrimination result rather than blind localisation. Crucially, 9XZG replicate variance was dominated by long-range protein–protein electrostatics ($\Delta G_{\text{ternary}}$ spread 0.1–24.7, mean `12.1 kcal/mol`), whereas $\Delta G_{\text{bridge}}$ showed 4.4-fold lower replicate spread (0.11–7.22, median 1.95, mean `2.73 kcal/mol`). Deliberately misassigning KAT2A's two structural $Zn^{2+}$ ions to CRBN shifted $\Delta G_{\text{ternary}}$ by `239.1–250.5 kcal/mol` (-291.9 → -52.9) yet shifted $\Delta G_{\text{bridge}}$ by only `0.40 kcal/mol` (-25.74 → -26.14), demonstrating why isolating the short-range glue-bridging term suppresses both protein–protein variance and metalloprotein electrostatic artifacts. Because 10DW and 9NFR are n = 1 runs with margins (`1.3–2.8 kcal/mol`) comparable to 9XZG's median ΔG_bridge spread (`1.95 kcal/mol`), we treat cross-patch localisation as proof-of-concept and explicitly pre-register $\Delta G_{\text{bridge}}$ (always reported alongside $\Delta G_{\text{ternary}}$) as the designated cross-patch locator for matched-length n ≥ 3 replication and genuinely held-out post-August 2026 / MGTbind targets. Notably, explicit-solvent MD served strictly as a patch ranker rather than a geometric refiner: end-of-MD DockQ drifted downward on all three winning trajectories (9XZG 0.578 → 0.332, 10DW 0.368 → 0.289, 9NFR 0.212 → 0.181), whereas all three pre-MD blind seed poses (0.576, 0.389, 0.265; all `22/22` PoseBusters) and all three n = 20 deep-sampling medians (0.248, 0.385, 0.290) achieved CAPRI Acceptable accuracy (**Extended Data Table 2**).

To evaluate interfacial cooperativity and mutational sensitivity across independent velocity seeds, we analyzed 66 explicit-solvent production trajectories totaling 348 ns across calibration (21 × 8 ns = 168 ns) and clinical/E3 panels (45 × 4 ns = 180 ns)—comprising 17 initial trajectories (9 × 8 ns + 8 × 4 ns = 104 ns) supplemented by 49 newly executed multi-seed trajectories (12 × 8 ns + 37 × 4 ns = 244 ns; independent velocity seeds 142, 242, 342). Across all 49 newly executed trajectories, CRBN's tetrahedral Sγ–Zn–Sγ coordination remained anchored at 109.4° (mean within-run SD 5.5°, ideal 109.47°; **Extended Data Fig. 2c**). As a scoring-function ionic-strength sensitivity check (not an independent MD replication), rescoring the identical 30 snapshots per trajectory with physiological 0.15 M NaCl Debye–Hückel screened OBC2 GBSA ($\kappa = 1.275\ \text{nm}^{-1}$) tracked zero-salt OBC2 GBSA closely across all 21 simulated arms (Pearson $r = 0.960$, $p = 6.4 \times 10^{-12}$, Spearman $\rho = 0.922$; **Extended Data Fig. 2b**; note the 0.15 M WT reference is n = 1 from WT rep3). Over n = 3 × 8 ns replicates (**Fig. 4d,e**, **Extended Data Table 4**), zero-crystal BioEmu-2 WT + TRI-611 (3S) (`−41.8 ± 1.6 kcal/mol`, 0.15 M sensitivity -45.2, end DockQ = 0.748) closely matched cryo-EM 9XZG (n = 2: -48.6 ± 2.4, Welch $p = 0.15$) on the R1382–D149 (100%) and Y1385–TRI-611 (91% vs. 98%) anchors. We next performed *in silico* alanine-scan ablations of the three primary cryo-EM interface anchors (R1382A, Y1385A, D1389A) alongside an apo NoGlue control (Conery *et al.* [9] assayed only the bulky steric knockout ALK D1389W in NCI-H3122 cells—which abrogated degradation without affecting cell viability, Extended Data Fig. 4e–f—reported being unable to engineer Arg1382 mutants, and did not test Y1385A, R1382A, or D1389A; direct simulation of D1389W is prioritized for future experimental calibration). Across these *in silico* contact ablations, explicit-solvent MD resolved the energetic hierarchy of the interface: R1382A collapsed across all three seeds (`−26.3 ± 0.7 kcal/mol`, $\Delta\Delta G = +15.5$, Welch $t = 8.95$, $p = 0.0042$, 93.4% PPI loss), NoGlue lost `+8.1 kcal/mol` (-33.7 ± 3.7, $p = 0.14$, $\Delta G_{\text{bridge}} = 0.0$), Y1385A (-36.5 ± 2.4, $\Delta\Delta G = +5.4$, $p = 0.15$) incurred the largest direct glue-bridge penalty (`−13.4 → −9.6 kcal/mol`, 71% of total loss), and D1389A remained WT-like (-39.5 ± 2.0, $p = 0.42$).

Finally, a matched-pose chiral control revealed a decisive complementarity between the generative and physical layers in enantioselective CRBN-pocket recognition (**Fig. 4d,e**). Although Conery *et al.* [9] synthesized and assayed TRI-611 as a racemate (±, via base-catalyzed alkylation with racemic 3-bromopiperidine-2,6-dione, typical of aqueous-epimerizing glutarimides), the deposited cryo-EM structure 9XZG (RCSB ligand A1CRM, independently verified as 3D CIP (3S) at atom C2) selectively resolves the **(3S) enantiomer** inside CRBN's tri-Trp cage. Seeded from BioEmu-2's own pose for the non-crystallographic (3R) antipode (C03 fr1), the complex collapsed in total $\Delta G_{\text{ternary}}$ (`−22.9 kcal/mol`, $\Delta\Delta G = +18.9$, end DockQ = 0.438, R1382–D149 = 0%, Y1385–TRI = 3%). Its paradoxically more negative $\Delta G_{\text{bridge}}$ (-20.1 vs. `−13.4 kcal/mol` for WT) despite losing native Y1385–TRI-611 contact reflects structural collapse of the protein–protein interface ($\Delta G_{\text{pp}} = -2.8$): inverting the stereocenter leaves the glue wedged non-productively against alternative ALK residues while prying CRBN and ALK apart, so $\Delta G_{\text{bridge}}$ is measuring a disrupted non-native geometry rather than productive bridging. When we instead grafted a glutarimide-anchored ETKDGv3 (3R) conformer directly onto the (3S) DockQ = 0.776 frame (SAR03b, n = 3 × 8 ns, verified 3D CIP R), single-trajectory MM/GBSA failed to reject it (`−49.6 ± 2.1 kcal/mol`, 0.15 M sensitivity -51.0; **Fig. 4d**, purple dashed bar) because single-trajectory endpoint scoring cancels both internal glutarimide strain and binary CRBN-pocket affinity loss. Taken together with the generative null controls (**Fig. 3**), this demonstrates a strict division of labor: BioEmu-2 enforces enantioselective CRBN-pocket recognition, whereas explicit-solvent MD enforces interfacial cooperativity within the active pose.

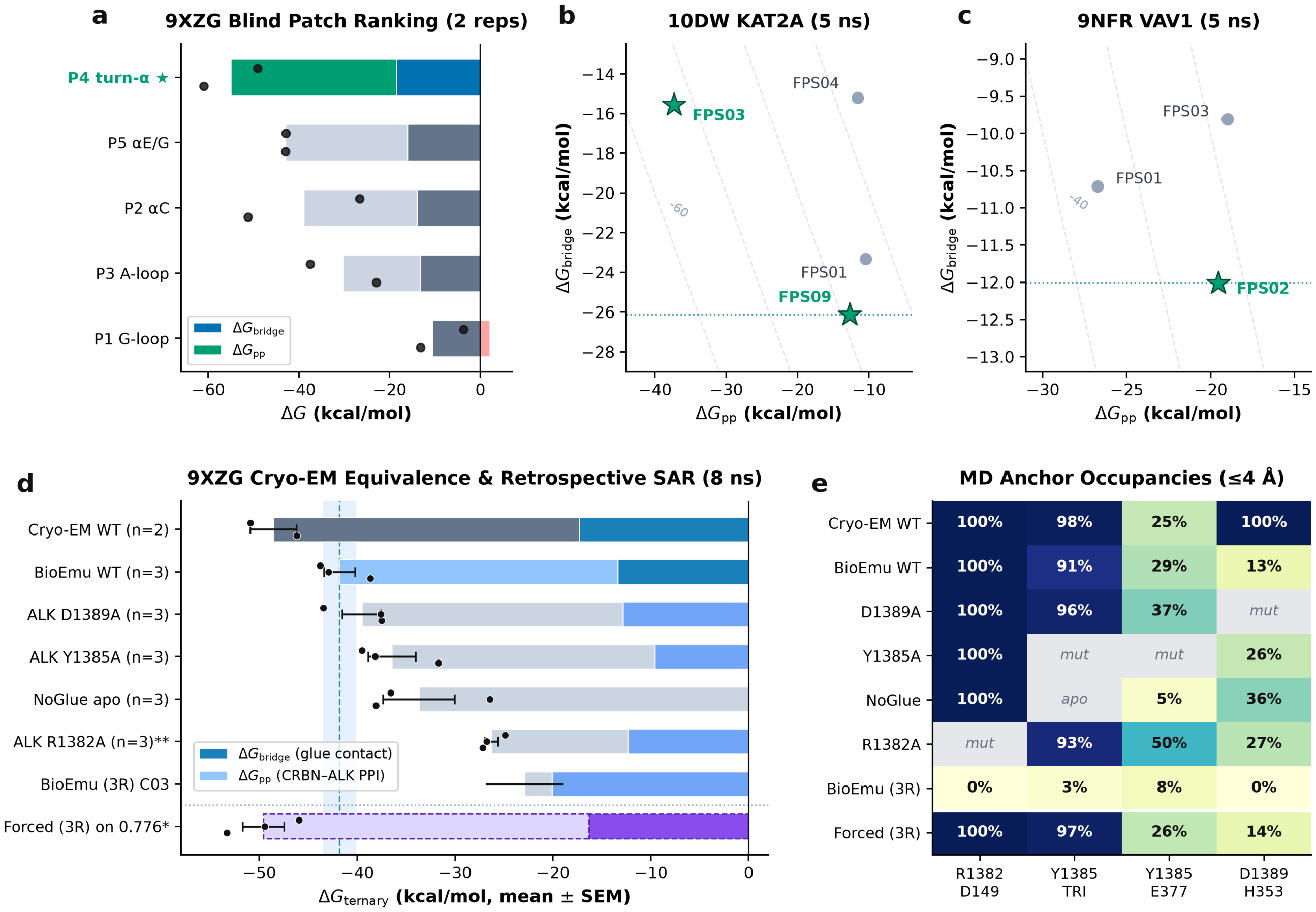

**Figure 4 | Explicit-solvent physics ranks 2/2 blind FPS degrons and 9XZG by $\Delta G_{bridge}$ (1/2 blind and 9XZG by $\Delta G_{ternary}$) and probes n = 3 cooperativity and enantioselective recognition.** **a–c**, Blind PBC-unwrapped MM/GBSA patch ranking ($\Delta G_{ternary} = \Delta G_{pp} + \Delta G_{bridge}$) from zero-crystal BioEmu-2 poses: 9XZG 5-patch stacked bars (2 reps; native P4 #1/5 in both reps on both metrics, −55.1 kcal/mol; pink segment on P1 = repulsive +2.1 $\Delta G_{pp}$, **a**) and 2D thermodynamic phase-space maps ($\Delta G_{pp}$ vs. $\Delta G_{bridge}$; green stars = native patches, dotted blue = $\Delta G_{bridge}$ Rank #1 floor) for 10DW (n = 1, FPS09 #1 by $\Delta G_{bridge}$ −26.1 kcal/mol, FPS03 #1 by $\Delta G_{ternary}$ -52.9, **b**) and 9NFR (n = 1, FPS02 #1 by $\Delta G_{bridge}$ −12.0 kcal/mol, #2 by $\Delta G_{ternary}$ -31.6, **c**). **d**, 9XZG Cryo-EM equivalence, *in silico* alanine-scan ablations, and chiral recognition controls (8 ns, n = 3 independent velocity seeds unless noted): stacked bars ($\Delta G_{bridge} + \Delta G_{pp}$), mean ± SEM, and individual replicate dots (** Welch $p = 0.0042$ for R1382A). The purple dashed bar (Forced (3R) on 0.776*, -49.6 ± 2.1) proves single-trajectory MM/GBSA alone misses a forced (3R) swap, whereas BioEmu-2 (BioEmu (3R) C03, -22.9) enforces enantioselective (3S) CRBN-pocket recognition. **e**, Atomic anchor occupancy (≤ 4.0 Å) heatmap across the eight calibration arms (apo/mut = absent/mutated residue), contrasting collapse of BioEmu (3R) (0% / 3%) with artificial retention in Forced (3R) (100% / 97%).

### Prospective TRI-611 resistance is predicted to arise from the induced CRBN–ALK neo-interface across target and E3 ligase

Having evaluated the decoupled simulator across ten post-cutoff ternary structures, specificity controls, and *in silico* contact ablations, we deployed it prospectively ahead of Phase 1/2 clinical resistance and ctDNA readouts for TRI-611 (NCT07491497, actively recruiting since March 2026). Because TRI-611 recruits the ALK C-lobe turn-helix (1357–1392, RefSeq NM_004304) ~25 Å from the ATP-binding cleft (1123–1269) and acts synergistically with orthosteric ALK TKIs [9], its 17 ternary-interface *ALK* residues (P1357, R1360, T1363, Q1364, Q1367, D1372, R1373, P1374, I1378, R1382, Y1385, C1386, Q1388, D1389, P1390, D1391, V1392; full table in Source Data) encode 103 genetically reachable 1-nucleotide somatic missense variants—including three methyl-CpG deamination hotspots (R1360Q, R1360W, P1390L)—whereas laboratory knockouts (D1389W = 3 nt; Y1385A, R1382A, R1360A = 2 nt) require multi-nucleotide changes. Notably, human genomic databases already record R1360Q, R1360W, P1390L, and R1382T in gnomAD (AF = $4.0×10^{-6}$ to $2.0×10^{-5}$) and R1382K, R1382S, and Y1385H in ClinVar, and apo ALK R1382 is 40.0% solvent-exposed (109.6 $Å^2$) with zero catalytic contacts—supporting structural viability of surface substitutions even though Conery *et al.* [9] were unable to engineer Arg1382 variants in NCI-H3122 cells and tumor fitness of each escape allele remains to be tested experimentally. We simulated 15 clinically relevant variants at n = 3 × 4 ns each (45 trajectories, 180 ns): ten 1-nt *ALK* degron variants (including R1382G and R1382K), four 1-nt *CRBN* interface variants (D149N, F102S, E377K, H353Y), and the clinically validated ATP-pocket TKI solvent-front resistance mutation ALK G1202R [9,19,20] (**Fig. 5**, **Table 2**, **Extended Data Fig. 2**).

Independent-replicate Welch's *t*-tests with Benjamini–Hochberg false-discovery-rate (FDR) correction across all 15 tested variants stratified the panel into three prospective tiers relative to BioEmu-2 WT (−41.8 ± 1.6 kcal/mol; **Fig. 5a,b**, **Table 2**). Five variants met the Tier-1 prioritization criteria ($\Delta\Delta G_{\text{ternary}} \geq +8.0$ kcal/mol and nominal Welch $p < 0.05$, all preserving direction and magnitude under 0.15 M Debye–Hückel ionic-strength rescoring). Two survived multiple-testing correction at Benjamini–Hochberg FDR $q < 0.05$: ALK R1382G (AGG>GGG; −24.0 ± 1.2 kcal/mol, $\Delta\Delta G = +17.9$, Welch $t = 8.90$, $p = 0.0012$, $q = 0.018$—also clearing Bonferroni $\alpha = 0.05/15 = 0.0033$; 0.15 M rescoring +19.3), representing the single largest predicted escape liability; and the charge-preserving substitution ALK R1382K (AGG>AAG; -29.8 ± 1.1, $\Delta\Delta G = +12.0$, $t = 6.18$, $p = 0.0049$, $q = 0.037$, 0.15 M rescoring +13.9), proving that bidentate guanidinium geometry against CRBN D149 is strictly required. Three additional Tier-1 candidates reached nominal $p < 0.025$ with borderline FDR ($q$ = 0.057–0.063, classified as suggestive high-priority escape candidates): the reciprocal E3-ligase partner CRBN D149N (−29.1 ± 2.4 kcal/mol, $\Delta\Delta G = +12.7$, $t = 4.45$, $p = 0.0152$, $q = 0.057$, 0.15 M rescoring +15.7), which resides on the CRBN Lon domain far from the tri-Trp IMiD pocket and classical G-loop degrons and therefore predicts an ALK-selective, non-pan-IMiD E3 resistance mechanism; the methyl-CpG hotspot ALK R1360Q (CGG>CAG; -32.5 ± 0.8, $\Delta\Delta G = +9.3$, $t = 5.26$, $p = 0.0141$, $q = 0.057$, 0.15 M rescoring +10.1), showing sub-1 kcal/mol replicate precision despite making zero direct heavy-atom contacts with TRI-611 (0 ligand contacts, 33 CRBN Lon contacts); and ALK Y1385H (TAC>CAC; -31.9 ± 2.0, $\Delta\Delta G = +9.9$, $t = 3.82$, $p = 0.0209$, $q = 0.063$, 0.15 M rescoring +11.6), which abolishes the Y1385–E377 H-bond (3% vs. 29%).

Seven additional variants fell into an intermediate or high-variance Tier-2 watch group ($\Delta\Delta G$ = +4.2 to +9.1 kcal/mol, nominal $p$ = 0.06–0.34, $q$ = 0.16–0.42): CRBN H353Y (+9.1 ± 4.5, wide replicate spread across seeds), CpG hotspots ALK P1390L (+6.4) and ALK R1360W (+5.9), ALK Y1385F (+5.8), ALK Y1385S (+5.3, $\Delta\Delta G_{\text{bridge}} = +2.2$), CRBN F102S (+5.1), and ALK Y1385C (+4.2). Three variants remained WT-like in Tier 3 ($\Delta\Delta G \leq +2.1$ kcal/mol, $p > 0.60$, $q > 0.70$): ALK G1202R (−42.3 ± 0.7 kcal/mol, $\Delta\Delta G = -0.5$, $p = 0.78$, 0.15 M rescoring -43.4), directly matching Conery *et al.*'s experimental demonstration of full WT-equivalent TR-FRET potency, ternary $K_{\text{d}}$, ubiquitination, sub-nanomolar cellular $IC_{50}$, and xenograft regression for G1202R and L1196M/G1202R [9]; ALK D1389N (-42.4 ± 3.1, $\Delta\Delta G = -0.6$, $p = 0.87$); and CRBN E377K (-39.7 ± 3.4, $\Delta\Delta G = +2.1$, $p = 0.61$). Crucially, benchmarking our tier thresholds against the calibration controls reveals an explicit power floor at n = 3: whereas the strong salt-bridge ablation R1382A (+15.5 kcal/mol, $p = 0.0042$) clears Tier 1 decisively, both NoGlue (+8.1 kcal/mol, $p = 0.14$) and the *in silico* contact ablation Y1385A (+5.4 kcal/mol, $p = 0.15$, landing in Tier 2 despite a +3.8 kcal/mol drop in $\Delta G_{\text{bridge}}$) fail the nominal $p < 0.05$ Tier-1 gate. Consequently, the n = 3 Tier-1 threshold prioritizes large-effect neo-interface disruptors ($\Delta\Delta G \geq +9$ kcal/mol) rather than achieving complete sensitivity, and Tier-2 or Tier-3 assignments—particularly direct glue-contact substitutions (Y1385S, Y1385C) or steric perturbations at D1389 (where bulky D1389W abrogates degradation in cells [9])—cannot be read as confirmed clinical tolerance without deeper replication (n = 5–8) or cellular validation.

Decomposing each mutation's destabilization into CRBN–ALK protein–protein loss ($\Delta\Delta G_{\text{pp}}$) versus direct drug-contact loss ($\Delta\Delta G_{\text{bridge}}$) revealed a sharp mechanistic contrast with ATP-site kinase inhibitors that persisted under physiological ionic-strength rescoring (**Fig. 5a**, **Table 2**). Whereas orthosteric TKI resistance (G1202R, L1196M) arises from direct steric clash with the small molecule [19,20], among on-target degron-mutational routes (complementing bypass resistance pathways such as MET overexpression demonstrated by Conery *et al.*, Extended Data Fig. 10j–k [9]), 81–94% of Tier-1 destabilization at 0 M—and 81–96% under 0.15 M NaCl Debye–Hückel rescoring (ALK R1382G: 93.5% PP; CRBN D149N: 95.7% PP; ALK R1382K: 93.6% PP; ALK R1360Q: 94.6% PP; ALK Y1385H: 81.4% PP)—originates from disrupting the induced CRBN–ALK protein–protein neo-interface rather than direct steric clash with TRI-611. Notably, this attribution is geometrically grounded independent of MM/GBSA partitioning: ALK R1360Q makes zero direct contacts with TRI-611 (33 CRBN Lon contacts) and CRBN D149N sits on the Lon domain outside the IMiD pocket. By contrast, pure direct-contact substitutions (`Y1385A/S/C`) produce weaker total penalties (+4.2 to `+5.4 kcal/mol` at 0 M, 41–71% direct glue term).

A complementary 3D structural superposition of 11 human receptor tyrosine kinases onto 9XZG (**Extended Data Table 5**) explained the experimentally observed kinase selectivity of TRI-611 [9]. Six kinases (IGF1R, INSR, KIT, MAP3K7, PDGFRB, ROS1) suffer direct backbone steric clashes with CRBN (5–213 clashes < 2.5 Å), whereas four (EGFR, ERBB4, NTRK1, RET) are sterically accommodated (0 clashes) yet motif-incompatible—lacking Y1385 and exhibiting elevated turn-helix backbone divergence (1.49–2.39 Å Cα RMSD). Both the predicted ROS1 steric clash and `NTRK1/TRKA` motif incompatibility directly match Conery *et al.*'s experimental TR-FRET, degradation, and viability profiling showing zero TRI-611 engagement of ROS1 or `TRKA/B/C` (Fig. 1b and Extended Data Fig. 2k–l [9]), while uniquely LTK combines zero steric clashes (0.34 Å turn-helix RMSD) with full `5/5` RYQDP conservation.

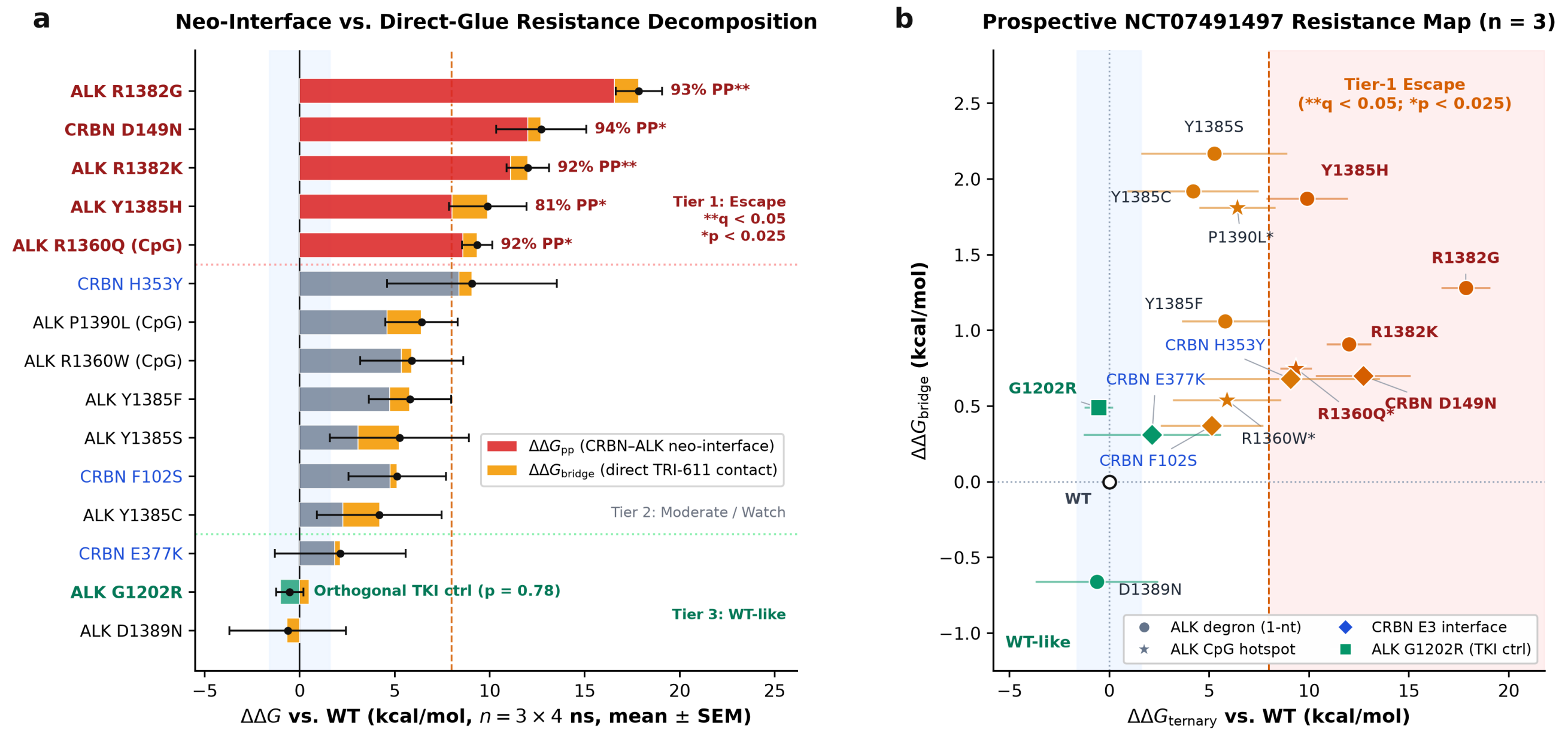

**Figure 5 | Prospective clinical resistance to TRI-611 (NCT07491497) among on-target degron-mutational routes is governed by the CRBN–ALK neo-interface across target and E3 ligase.** **a**, Energy decomposition across all 15 simulated *ALK* and *CRBN* variants (n = 3 × 4 ns, mean ± SEM vs. WT `−41.8 ± 1.6 kcal/mol`) into CRBN–ALK protein–protein neo-interface loss ($\Delta\Delta G_{pp}$, red/slate) and direct TRI-611 contact loss ($\Delta\Delta G_{bridge}$, amber). Across all five Tier-1 escape candidates (ALK R1382G and ALK R1382K, ** Benjamini–Hochberg $q < 0.05$; suggestive ALK R1360Q, CRBN D149N, and ALK Y1385H, * nominal Welch $p < 0.025$, $q = 0.057–0.063$), 81–94% of destabilization at 0 M (81–96% under 0.15 M Debye–Hückel rescoring) arises from the neo-interface, whereas experimentally validated TKI-resistant ALK G1202R (green, $p = 0.78$) and ALK D1389N remain WT-like. **b**, Two-dimensional prospective NCT07491497 resistance map ($\Delta\Delta G_{ternary}$ ± SEM vs. $\Delta\Delta G_{bridge}$) distinguishing 1-nt *ALK* degron variants (circles; stars/* = CpG hotspots), *CRBN* E3-ligase interface variants (diamonds), and experimentally validated distal TKI-resistant ALK G1202R (green square).

## Discussion

This study reframes computational molecular glue modeling around the operational bottleneck that gates drug discovery: identifying where a molecular glue binds on a non-canonical target—and how somatic mutations break that ternary complex—without first solving an experimental cryo-EM or X-ray structure. Earlier benchmarks showed that static co-folding models underperform on molecular glues [28] and emit miscalibrated ipTM scores [29], while template-matching platforms [10,32] and fixed-interface free-energy workflows [33] depend on known binding modes. By decoupling blind geometric exploration from explicit-solvent atomistic physics, experimental structural biology can move downstream of degron discovery rather than gating it upstream.

Our results generalize to ternary molecular glue complexes a principle recently observed for monomeric protein stability [36]: generative conformational emulators can sample physically informative 3D structures whose native sampling frequencies or neural dynamics readouts fail to resolve free-energy differences, whereas evaluating those same conformations with an external physical energy function unlocks thermodynamic resolution without retraining.

Here, reciprocal negative controls prove that neither layer suffices on its own. Static co-folding (Boltz-2) suffers from evolutionary prior lock-in, emitting high confidence (ipTM ≈ 0.92–0.93 at DockQ = 0.039) on both wild-type 9XZG and its *in silico* Y1385A anchor ablation. Generative conformational emulation (BioEmu-2) escapes this lock-in under a single 12 Å restraint (~20-fold higher Acceptable yield than restrained rigid-body docking, bounded empirically by Stage-0 E3-pocket anchoring < 3 Å) and enforces enantioselective CRBN-pocket recognition ((3S) vs. (3R)), yet cannot sense cooperativity (NoGlue, Y1385A) or rank patches via neural propagation ($r$ = -0.19). Conversely, our matched-pose (3R) boundary control (SAR03b, `−49.6 ± 2.1 kcal/mol`) proves that single-trajectory MM/GBSA alone fails to reject a forced glutarimide inversion because it cancels internal ligand strain and binary CRBN-pocket binding loss. Combining the two layers resolves both blind spots: BioEmu-2 generates flexible, enantioselectively assembled poses while explicit-solvent physics separates cross-patch localisation (where we pre-register $\Delta G_{\text{bridge}}$—4.4× lower replicate spread on 9XZG and invariant to `0.40 kcal/mol` under a `239 kcal/mol` $Zn^{2+}$ misassignment—always reported alongside $\Delta G_{\text{ternary}}$) from within-patch cooperativity readout ($\Delta G_{\text{ternary}}$, consistent under 0.15 M ionic-strength rescoring, $r = 0.960$).

Deploying this simulator ahead of clinical resistance and ctDNA readouts for NCT07491497 also establishes a biophysical framework for on-target molecular glue resistance. Functional mutagenesis of E3 ligases has shown that acquired degrader resistance frequently maps to non-obvious E3 hotspots [8]. Our n = 3 resistance atlas extends that insight symmetrically across both partners of a non-canonical trimer: whereas ATP-site TKI-resistant ALK G1202R leaves TRI-611 binding intact ($p = 0.78$, matching Conery *et al.* [9]), among on-target degron-mutational routes (complementing bypass pathways such as MET overexpression [9]), 81–94% of Tier-1 destabilization at 0 M—and 81–96% under physiological 0.15 M Debye–Hückel rescoring—arises from disrupting the glue-induced CRBN–ALK protein–protein neo-interface (ALK R1382G and ALK R1382K at FDR $q < 0.05$, alongside suggestive candidates CRBN D149N, ALK R1360Q, and ALK Y1385H). This carries two direct translational consequences. First, pocket-only mutagenesis scanning within 5 Å of the drug misses the dominant neo-interface resistance residues (R1382, R1360, and CRBN D149, the latter predicting ALK-selective E3 escape that spares canonical IMiD substrates). Second, whereas direct drug-contact substitutions (`Y1385H/S`) may be addressable through medicinal-chemistry tuning of the glue warhead, breaking the `11–17 kcal/mol` ALK R1382–CRBN D149 electrostatic clamp removes protein–protein cooperativity that small-molecule edits alone can rarely compensate.

Seven transparent limitations bound the present study and guide next-stage expansion. First, candidate surfaces were not generated blind for every target: farthest-point sampling on the blind BioEmu-2 monomer produced the patch sets for 10DW, 9NFR, 9H59, 9W2F, and 8TZX, whereas the five 9XZG surfaces were enumerated anatomically after publication of the experimental structure (even though evenly spaced restraints inside P4 avoid encoding interface geometry and automated blind FPS on ALK independently places a patch center within 1375–1395). We therefore exclude 9XZG from the blind cross-patch localisation statistic and present it as a template-free reconstruction benchmark; excluding 9XZG, the **Table 1** comparison against blind Boltz-2 holds at paired Wilcoxon $p = 0.039$ (`7/9` vs. `2/9` Medium), while the corresponding Fisher test and contact-steered comparisons do not reach nominal significance. Second, bioemu2-preview [37] does not publish an exact PDB training cutoff date; although blind BioEmu-2 failure across 9W2F, 9H59, 9XZG, 9NFR, 23SR, and 9GGN argues strongly against memorization, confirmation from the authors is pending. Third, ten benchmark complexes (two blind FPS localisation targets at n = 1 with `4/12` 10DW patches executed, 9XZG reconstruction, and 9W2F prepared but not yet run) establish proof-of-concept rather than held-out validation; matched-length n ≥ 3 replication on 10DW, 9NFR, and 9W2F plus genuinely held-out post-August 2026 / MGTbind [31] complexes testing our pre-registered $\Delta G_{\text{bridge}}$ locator (alongside $\Delta G_{\text{ternary}}$) are the priority next steps. Fourth, Y1385A, R1382A, and D1389A are *in silico* structural-contact ablations rather than published experimental measurements from Conery *et al.* [9] (who tested D1389W and were unable to engineer R1382 mutants); directly simulating D1389W and testing tumor fitness of `R1382G/K` remain open benchmarks. Fifth, single-trajectory MM/GBSA omits conformational and translational entropy ($-T\Delta S$), cancels internal ligand strain (SAR03b), and its 0.15 M salt evaluation rescored identical 0 M snapshots (WT n = 1 reference) rather than running independent salt trajectories; moreover, at n = 3, Tier-1 statistical power resolves large-effect disruptors (R1382A, $p = 0.0042$) while missing moderate or higher-variance ablations (NoGlue $p = 0.14$, Y1385A $p = 0.15$), so scores should be treated as specific prioritization indices rather than calibrated $K_{\text{d}}$ values until extended to n = 5–8 replicates, alchemical free-energy perturbation [26], or DMS calibration (GluePCA [32]). Sixth, fixed-charge $Zn^{2+}$ with harmonic CYM restraints maintains ideal tetrahedral geometry (109.4° ± 5.5°) but approximates polarizable or bonded metal force fields. Seventh, all NCT07491497 *ALK* and *CRBN* escape tiers remain prospective computational predictions deposited ahead of cellular mutagenesis and clinical ctDNA readouts for independent falsification.

## Methods

### Benchmark curation, structural alignment, and physicality auditing

Ten experimental ternary molecular glue complexes released between 2024-03-13 and 2026-08-19—all strictly after Boltz-2's 2023-06-01 structural cutoff—were retrieved from RCSB PDB in mmCIF format (8VL9, 8TZX, 9GGN, 9H59, 9NFR, 9W2F, 11MR, 23SR, 10DW, 9XZG; 2.50–3.40 Å resolution [9–18]), extracting resolved E3 and target sequences, canonical isomeric Chemical Component Dictionary SMILES, and structural $Zn^{2+}$ ions. Ternary interface accuracy was evaluated with CAPRI DockQ [44] (fnat, iRMS, LRMS; Acceptable ≥ 0.23, Medium ≥ 0.49, High ≥ 0.80). Ligand placement was quantified after E3-pocket backbone alignment via both heavy-atom ligand RMSD and ligand centroid shift (defined across all 10 complexes, including 9NFR where 9NFR.cif resolves `21/29` heavy atoms of A1BYX). External chemical and protein–ligand physicality was audited on the exact reported DockQ_max and blind-seed frames using PoseBusters (v0.6.5, config="dock", 22 checks [45,46]).

### All-atom co-folding foundation model (Boltz-2)

Boltz-2 (v2.2.1, Passaro, Corso, Wohlwend *et al.* [34]) is an AlphaFold 3–derived biomolecular co-folding foundation model combining multiple sequence alignments (MSAs) with a 64-layer PairFormer trunk, a Cartesian all-atom diffusion module jointly modeling proteins, nucleic acids, ions, and small molecules, a supervised binding-affinity module trained on curated $K_d$/$K_i$/$IC_{50}$ measurements, and optional inference-time steering potentials (`--use_potentials`). Because co-folding conditions ternary generation heavily on evolutionary pair representations and static PDB co-crystal priors (cutoff 2023-06-01), non-canonical neosubstrates lacking conserved degron motifs are vulnerable to canonical-interface lock-in. We executed blind Boltz-2 (`--model boltz2`, `--use_msa_server`, `--recycling_steps 10`, `--sampling_steps 200`, n = 5, seed 42) and contact-steered Boltz-2 (`--use_potentials`, force: True, max_distance: 10.0 Å, 4 target residues plus 1 E3 pocket anchor, n = 10 on non-canonical targets).

### Generative equilibrium conformational emulator (BioEmu-1 and BioEmu-2) and baselines

Unlike static co-folding architectures or inference-guided AlphaFold 3 ensembles [27], the BioEmu family models thermodynamic equilibrium conformational distributions directly. BioEmu-1 (Lewis *et al.*, *Science* 2025 [35]) introduced a Distributional Graphormer–inspired score-based denoising diffusion model trained jointly on static structures, over 200 ms of aggregate molecular dynamics trajectories, and experimental protein-stability data to sample backbone ensembles capturing cryptic pockets and domain transitions. BioEmu-2 (bioemu2-preview, Microsoft Research AI for Science [37]) extends this framework to an approximately 500M-parameter all-atom Cartesian diffusion model decoupling sequence encoding from 3D coordinate generation, supporting optional MSA input, inference-time inter-atom contact conditioning, and time-lagged neural trajectory propagation (bioemu2 propagate) via an implicit transfer operator. All BioEmu-2 runs used bioemu2-preview (bf16-mixed, edm sampler, physicality_mode="high_quality", blind n = 10; results reflect the pre-release checkpoint).

Candidate surfaces were generated in two ways. For 10DW, 9NFR, 9H59, 9W2F, and 8TZX, exposed target Cα atoms (top 60% solvent-exposure proxy) were extracted exclusively from each blind BioEmu-2 target monomer (zero crystal coordinates) and greedily partitioned by farthest-point sampling ($R_{cover}$ = 17.0 Å) into 3–12 patches (10DW: 12 FPS patches FPS01–FPS12 generated, of which the top 4 by blind t = 0 glue–target heavy-atom contact count ≤ 4.5 Å—FPS01_C41, FPS03_C133, FPS04_C252, FPS09_C100—were carried to MD; 9NFR: all 3 FPS patches FPS01–FPS03 executed in MD; 9W2F: 4 FPS patches prepared, not yet executed). For 9XZG, by contrast, five anatomical surfaces (P1 N-lobe G-loop 1121–1129, P2 αC 1158–1170, P3 A-loop 1287–1304, P4 C-lobe turn-helix 1376–1391, P5 C-lobe αE/αG 1330–1345) were enumerated by hand after publication of the experimental structure; although restraint anchors inside P4 were spaced evenly (`1376/1380/1384/1388`) rather than centered on contact residues and automated blind FPS on ALK independently places a patch center within 1375–1395, 9XZG is excluded from the blind cross-patch localisation statistic and reported as a template-free reconstruction benchmark. Each patch center received a single 12.0 Å distance restraint to the E3 pocket anchor (CRBN H353 or KBTBD4 T355; initial sweep n = 5 on 9H59/9GGN/23SR or n = 10 on 9XZG/9W2F, plus n = 20 deep sampling with seed 101 on winning patches—giving the `/5`, `/10`, `/20`, `/25` [5+20], and `/30` [10+20] denominators in **Table 1**). For the restrained rigid-body comparator, 4,000 uniformly sampled $SO(3)$ rotations and translations satisfying the identical 12.0 Å restraint were filtered for backbone steric clashes (min Cα–Cα ≥ 3.5 Å) and scored by exact CAPRI DockQ on apo ALK monomer (B01_ALK_WT_apo) and holo crystal monomers (9XZG, 10DW, 9NFR). Neural dynamics ranking (bioemu2 propagate) generated 3 × 1 μs unconstrained trajectories for all 50 9XZG Stage-1 poses (150 μs total).

## Explicit-solvent atomistic MD and MM/GBSA free-energy decomposition

The single highest glue-burial BioEmu-2 frame per patch (blind t = 0 ligand–target heavy-atom contacts ≤ 4.5 Å) was transferred directly into explicit-solvent atomistic MD without experimental coordinates. Proteins were prepared with PDBFixer (pH 7.4, applying targeted point mutations on either ALK chain C or CRBN chain B), selectively deprotonating cysteine Sγ atoms within 3.2 Å of $Zn^{2+}$ for AMBER14SB (ff14SB [39]) CYM typing with tetrahedral HarmonicBondForce restraints (r0 = 0.232 nm, k = 2000 kJ $mol^{-1}$ $nm^{-2}$). Small-molecule glues were parameterized with OpenFF 2.2.0 (Sage [40]) and NAGL graph-neural-network AM1-BCC partial charges [41] (noting that PDB 11MR resolves the HBS1L glue TNG-4857 from the TNG961 study [18], and 9XZG ligand A1CRM is crystallographically (3S)). For the matched-pose chiral boundary control (SAR03b), 60 ETKDGv3/MMFF94 conformers of the non-crystallographic TRI-611 (3R) antipode were aligned onto the (3S) glutarimide ring (O=C1CCC(N)C(=O)N1) of C01 fr4 (DockQ = 0.776), selecting the minimum-clash conformer with RDKit 3D CIP R verification.

Solutes were principal-axis aligned via a proper $SO(3)$ rotation (det $R$ = +1) into a 0.9 nm-padded truncated dodecahedral TIP3P water box (0.15 M NaCl). OpenMM 8 CUDA simulations [38] (LangevinMiddleIntegrator, 300 K, 1 bar, 4 fs hydrogen mass repartitioning 3.0 amu, 0.9–1.0 nm PME; independent velocity seeds 142, 242, 342) comprised energy minimization, 100 ps restrained NVT, 200 ps NPT equilibration, and 4–8 ns unrestrained production (179–268 ns/day on NVIDIA A100; 66 total calibration and clinical trajectories totaling 348 ns, composed of 17 initial runs totaling 104 ns plus 49 newly executed multi-seed trajectories totaling 244 ns). Trajectories were PBC-unwrapped (image_molecules, E3-anchored) using MDTraj [47] and MDAnalysis [48] prior to DockQ, tetrahedral Sγ–Zn–Sγ angle auditing, contact occupancy (≤ 4.0 Å), and single-trajectory MM/GBSA scoring [42] over the final 75% of production (30 snapshots):

$$\Delta G_{\text{ternary}} = \langle E_{\text{E3+glue+target}} - E_{\text{E3+glue}} - E_{\text{target}} \rangle = \Delta G_{\text{pp}} + \Delta G_{\text{bridge}}$$

evaluated with AMBER14SB + OpenFF 2.2.0 + OBC2 Generalized Born (mbondi2 radii/scales, $\varepsilon_{\text{in}}$ = 1.0, $\varepsilon_{\text{out}}$ = 78.5, NoCutoff [43]), assigning multi-zinc ions (10DW) strictly to their coordinating protein chain (< 4.5 Å). As a scoring-function ionic-strength sensitivity check (rather than independent salt MD), all 49 newly executed trajectories were simultaneously rescored on the exact same 30 snapshots with a physiological 0.15 M NaCl Debye–Hückel screened OBC2 CustomGBForce (κ = 1.275 $nm^{-1}$ at 300 K; WT salt reference n = 1 from WT rep3). Single-trajectory MM/GBSA cancels internal ligand conformational strain and omits $-T\Delta S$, explaining why SAR03b requires BioEmu-2's generative stage to enforce enantioselective (3S) CRBN-pocket recognition while accurately ranking mutations sharing the active (3S) anchor.

## Protocol deviations and statistical analysis

Compute-budget adjustments from internal planning were: 9XZG patch-ranking MD ran as 3 ns + 6 ns duplicates rather than 2 × 20 ns; 10DW (4/12 generated FPS patches) and 9NFR (3/3) ran at n = 1 × 5 ns; calibration alanine-scan and clinical/CRBN arms ran as n = 3 × 8 ns and n = 3 × 4 ns, respectively (rather than 2 × 15 ns); binary ALK monomer ensembles (B01–B04) ran at 100 frames per state rather than 500; and an unexecuted 9W2F MD folder in the raw archive is excluded from the executed multi-patch MD cohort (and will be reported as completing the original ten-target set—not as a held-out test—in future revision). Target-level benchmark comparisons (n = 10) used two-sided paired Wilcoxon signed-rank and Fisher's exact tests; per-sample hit yields are reported descriptively without sample-level $p$-values to avoid pseudoreplication. Neural propagate ranking (n = 50) used two-sided Spearman correlation. All n = 3 calibration and clinical MD arms report independent-seed means ± SEMs and two-sided Welch's $t$-tests (zero autocorrelated snapshot z-tests), with Benjamini–Hochberg FDR $q$-values computed across all 15 clinical/CRBN variants; 0 M versus 0.15 M salt rescoring concordance (n = 21 arms) used Pearson $r$ and Spearman ρ.

# Tables

## Table 1 | Post-Boltz-2-cutoff (2024–2026) multi-E3 molecular glue benchmark (exact single-frame audit)

| PDB [Ref] | Release | E3 / Target (aa) | Blind Boltz-2 (ipTM) | Blind BioEmu-2 | Steered Boltz-2 | FPS BioEmu-2 Frame | DockQ (hits ≥0.23) | Lig RMSD / Centroid (Å) | CRBN Hinge (Pred/Ref Å) | PoseBusters (v0.6.5) |
|---|---|---|---|---|---|---|---|---|---|---|
| 8TZX [17] | 2024-07 | CRBN / WIZ (26) | **0.775** (0.97) | **0.662** | 0.775 (blind) | blind `fr1/10` | **0.662** (10/10) | 1.70 / 1.01 | 14.8 / 18.7 | 22/22 |
| 11MR [18] | 2026-05 | CRBN / HBS1L (107) | 0.328 (0.94) | **0.571** | 0.328 (blind) | blind `fr7/10` | **0.571** (4/10) | 1.36 / 0.89 | 17.2 / 15.8 | 22/22 |
| 8VL9 [15] | 2024-03 | VHL / CDO1 (185) | 0.036 (0.57) | **0.544** | 0.036 (blind) | blind `fr1/10` | **0.544** (2/10) | 1.37 / 0.54 | — | 22/22 |
| 9H59 [14] | 2025-06 | CRBN / NEK7 (280) | 0.007 (0.67) | 0.007 | **0.625** (5/5) | `FPS02 fr0/5` | **0.583** (5/5) | 2.08 / 1.68 | 16.2 / 17.8 | 22/22 |
| 9W2F [13] | 2026-04 | CRBN / HuR (85) | **0.771** (0.95) | 0.159 | **0.772** (10/10) | `FPS04 fr7/10` | **0.620** (10/10) | 2.85 / 1.67 | 17.9 / 17.0 | 21/22 |
| 9XZG [9] | 2026-08 | CRBN / ALK (307) | 0.039 (0.92) | 0.034 | 0.150 (0/10) | `C01 fr4/20` | **0.776** (15/30) | 2.15 / 1.01 | 16.3 / 17.3 | 22/22 |
| 10DW [11] | 2026-08 | CRBN / KAT2A (289) | 0.263 (0.65) | 0.361 | 0.278 (2/10) | `deep20 fr8/20` | **0.541** (20/20) | 1.81 / 1.02 | 16.1 / 19.6 | 22/22 |
| 9NFR [10] | 2025-07 | CRBN / VAV1 (55) | 0.013 (0.78) | 0.011 | 0.142 (0/10) | `deep20 fr0/20` | **0.501** (15/20) | —* / 2.14 | 18.7 / 19.6 | 22/22 |
| 23SR [12] | 2026-07 | CRBN / CDK2 (298) | 0.052 (0.67) | 0.140 | 0.029 (0/10) | `deep20 fr18/20` | 0.264 (2/25) | 4.32 / 2.31 | 16.2 / 15.6 | 20/22† |
| 9GGN [16] | 2025-04 | KBTBD4 / HDAC2 (363) | 0.014 (0.51) | 0.018 | 0.040 (0/10) | `FPS06 fr0/5` | 0.103 (0/5) | — / 16.71 | — | 22/22‡ |

*Bold values indicate CAPRI Medium accuracy (DockQ ≥ 0.49). Every right-hand column (DockQ, Lig RMSD, Centroid, CRBN Hinge d(Cα D149, Cα E377), and PoseBusters v0.6.5 config="dock") is computed strictly on the single indexed frame listed in column 7. Candidate surfaces were generated blind by farthest-point sampling for every multi-patch target except 9XZG, whose five surfaces were enumerated anatomically after publication of the experimental structure (Methods); excluding 9XZG, FPS BioEmu-2 reaches Medium accuracy on `7/9` targets against `2/9` for blind Boltz-2 (paired Wilcoxon $p = 0.039$). Hit-rate denominators reflect the sampling protocol per target: `/10` blind (8TZX, 11MR, 8VL9) or FPS sweep (9W2F), `/5` initial FPS sweep (9H59, 9GGN), `/20` deep sampling (10DW, 9NFR), `/25` (5+20, 23SR), and `/30` (10+20, 9XZG). PDB 11MR resolves HBS1L with TNG-4857 from the TNG961 study [18]. *9NFR.cif resolves 21/29 heavy atoms of A1BYX at 3.4 Å, so full-atom RMSD is undefined and centroid shift (2.14 Å) is reported. †23SR FPS05 fr3 (DockQ = 0.251) passes `21/22`. ‡9GGN passes `22/22` ligand geometry checks but places UM171 16.71 Å outside the Kelch pocket.*

### Table 2 | Prospective NCT07491497 clinical resistance atlas across *ALK* and *CRBN* (n = 3 × 4 ns MD, 45 trajectories)

| Mutation | Side / Codon | CpG | $\Delta G_{0M}$ (mean ± SEM) | $\Delta\Delta G_{0M}$ | Welch $p$ ($q_{BH}$) | $\Delta G_{0.15M}$ ($\Delta\Delta G$) | % PP (0 M / 0.15 M) | Prospective Tier |
| --- | --- | --- | --- | --- | --- | --- | --- | --- |
| **ALK R1382G** | ALK / AGG>GGG | No | −24.0 ± 1.2 | +17.9 | 0.0012 (0.018) | −25.9 (+19.3) | 93% / 94% | Tier 1: Escape (FDR < 0.05) |
| **ALK R1382K** | ALK / AGG>AAG | No | −29.8 ± 1.1 | +12.0 | 0.0049 (0.037) | −31.3 (+13.9) | 92% / 94% | Tier 1: Escape (FDR < 0.05) |
| **ALK R1360Q** | ALK Lon / CGG>CAG | Yes | −32.5 ± 0.8 | +9.3 | 0.0141 (0.057) | −35.1 (+10.1) | 92% / 95% | Tier 1: Suggestive Escape |
| **CRBN D149N** | CRBN Lon (E3) | No | −29.1 ± 2.4 | +12.7 | 0.0152 (0.057) | −29.5 (+15.7) | 94% / 96% | Tier 1: Suggestive E3 Escape |
| **ALK Y1385H** | ALK / TAC>CAC | No | −31.9 ± 2.0 | +9.9 | 0.0209 (0.063) | −33.6 (+11.6) | 81% / 81% | Tier 1: Suggestive Escape |
| CRBN H353Y | CRBN TBD (E3) | No | −32.7 ± 4.5 | +9.1 | 0.1699 (0.268) | −34.0 (+11.2) | 93% / 94% | Tier 2: Watch (high var) |
| ALK P1390L | ALK / CCG>CTG | Yes | −35.4 ± 1.9 | +6.4 | 0.0632 (0.158) | −37.3 (+7.9) | 72% / 78% | Tier 2: Moderate / Watch |
| ALK R1360W | ALK Lon / CGG>TGG | Yes | −35.9 ± 2.7 | +5.9 | 0.1505 (0.268) | −35.5 (+9.7) | 91% / 93% | Tier 2: Moderate / Watch |
| ALK Y1385F | ALK / TAC>TTC | No | −36.0 ± 2.2 | +5.8 | 0.1028 (0.220) | −35.0 (+10.2) | 82% / 88% | Tier 2: Moderate / Watch |
| ALK Y1385S | ALK / TAC>TCC | No | −36.6 ± 3.7 | +5.3 | 0.2879 (0.393) | −33.9 (+11.3) | 59% / 86% | Tier 2: Moderate / Watch |
| CRBN F102S | CRBN Lon (E3) | No | −36.7 ± 2.6 | +5.1 | 0.1789 (0.268) | −37.8 (+7.4) | 93% / 95% | Tier 2: Moderate / Watch |
| ALK Y1385C | ALK / TAC>TGC | No | −37.6 ± 3.3 | +4.2 | 0.3367 (0.421) | −40.1 (+5.1) | 54% / 55% | Tier 2: Moderate / Watch |
| CRBN E377K | CRBN TBD (E3) | No | −39.7 ± 3.4 | +2.1 | 0.6148 (0.709) | −38.8 (+6.4) | 86% / 96% | Tier 3: WT-like (unconfirmed) |
| **ALK G1202R** | ATP-site TKI ctrl | No | −42.3 ± 0.7 | −0.5 | 0.7839 (0.840) | −43.4 (+1.8) | — / 74% | Tier 3: WT-like (distal TKI ctrl) |
| ALK D1389N | ALK / GAC>AAC | No | −42.4 ± 3.1 | −0.6 | 0.8676 (0.868) | −40.6 (+4.6) | — / — | Tier 3: WT-like (unconfirmed) |

*Every row is an n = 3 × 4 ns independent-seed replicate mean ± SEM relative to BioEmu-2 WT (0 M: `−41.8 ± 1.6 kcal/mol`, n = 3; 0.15 M Debye–Hückel scoring-function sensitivity rescoring on identical 30 snapshots: `−45.2 kcal/mol`, WT n = 1 from WT rep3, no salt SEM). Two-sided Welch's* t*-test* p*-values and Benjamini–Hochberg FDR $q_{BH}$ values are computed across all 15 variants. While strong salt-bridge ablation R1382A ($p = 0.0042$) clears Tier 1, NoGlue ($p = 0.14$) and* in silico *ablation Y1385A ($p = 0.15$) fail the nominal $p < 0.05$ gate at n = 3; accordingly, Tier 1 prioritizes large-effect disruptors rather than complete sensitivity, and Tier-2/Tier-3 assignments (except validated ALK G1202R [9]) cannot be read as confirmed clinical tolerance.*

# Extended Data Tables

## Extended Data Table 1 | Neural bioemu2 propagate null control (150 μs across 50 9XZG Stage-1 poses)

| Patch (n = 10 poses × 3 × 1 μs) | Best Start DockQ | Mean 1 μs Drift (Å) | Best-Frame Drift (Å) | Best-Drift Frame DockQ | Mean Contact Retention | Rank (Mean / Best-Frame Drift) |
|---|---|---|---|---|---|---|
| P1: N-lobe G-loop (decoy) | 0.022 | 6.33 | 3.38 | 0.019 | 0.61 | #1 / #1 (false) |
| **P4: C-lobe turn-helix (native)** | 0.576 | 6.76 | 5.05 | 0.158 | 0.69 | #2 / #5 (missed) |
| P2: N-lobe αC-helix (decoy) | 0.023 | 6.82 | 3.80 | 0.019 | 0.66 | #3 / #2 |
| P3: A-loop / P+1 (decoy) | 0.038 | 6.91 | 4.17 | 0.031 | 0.62 | #4 / #3 |
| P5: C-lobe αE/αG (decoy) | 0.050 | 6.91 | 4.50 | 0.032 | 0.68 | #5 / #4 |

## Extended Data Table 2 | Blind patch localisation and template-free reconstruction performance

| PDB | Complex | MD Patches / Generated (Random Top-1) | Blind Rank ($\Delta G_{\text{bridge}}$ / $\Delta G_{\text{ternary}}$) | Pre-MD Blind Seed DockQ | Seed Lig / Centroid (Å) | Seed PoseBusters | MD Start → End DockQ | Blind-Patch Deep (n=20) Median / Max DockQ |
|---|---|---|---|---|---|---|---|---|
| 9XZG | CRBN–TRI-611–ALK | 5 / 5 (1/5 = 20.0%) | #1/5 (P4) / #1/5 (P4) | 0.576 (Medium) | 1.20 / 0.75 | 22/22 | 0.578 → 0.332 | 0.248 / 0.776 (10/20 ≥0.23) |
| 10DW | CRBN–A1C5C–KAT2A | 4 / 12 (2/4 = 50.0%)* | #1/4 (FPS09) / #1/4 (FPS03) | 0.389 (Acceptable) | 2.19 / 1.35 | 22/22 | 0.368 → 0.289 | 0.385 / 0.541 (20/20 ≥0.23) |
| 9NFR | CRBN–MRT-23227–VAV1 | 3 / 3 (1/3 = 33.3%) | #1/3 (FPS02) / #2/3 (FPS02) | 0.265 (Acceptable) | — / 2.29 | 22/22 | 0.212 → 0.181 | 0.290 / 0.501 (15/20 ≥0.23) |

*Candidate surfaces were generated and selected blind for 10DW and 9NFR only; the five 9XZG surfaces were enumerated anatomically after publication of the experimental structure (Methods), so 9XZG is reported here as a template-free reconstruction benchmark and excluded from the blind localisation statistic. Across the two blind targets ($2/4$ native 10DW patches carried from 12 generated FPS patches into $n = 1$ MD, and $1/3$ on 9NFR), the joint random probability of ranking a native patch #1 across both executed MD panels is $2/4 \times 1/3 = 1/6$ (16.7%); the upstream blind burial filter reducing 10DW from 12 to 4 patches is part of the pipeline and its enrichment is not quantified. Both $\Delta G_{bridge}$ ($2/2$ blind targets) and $\Delta G_{ternary}$ ($1/2$) rankings are reported; $\Delta G_{bridge}$ is pre-registered for future matched-replicate ($n \geq 3$) and held-out validation. MD ranks patches without refining geometry (DockQ drifts downward on all three winning trajectories); all three pre-MD blind seeds and $n = 20$ deep-sampling medians reach CAPRI Acceptable accuracy ($\geq 0.23$).

## Extended Data Table 3 | Blind explicit-solvent OpenMM + OpenFF 2.2 patch ranking across three non-canonical glues

| Complex | Patch | Native | Reps (ns) | $\Delta G_{\text{ternary}}$ (kcal/mol) | Replicate Spread ($\Delta G_{\text{tern}}$ / $\Delta G_{\text{bridge}}$) | $\Delta G_{\text{pp}}$ (kcal/mol) | $\Delta G_{\text{bridge}}$ (kcal/mol) | Drift (Å) | Rank ($\Delta G_{\text{bridge}}$ / $\Delta G_{\text{tern}}$) |
|---|---|---|---|---|---|---|---|---|---|
| 9XZG | **P4: C-lobe turn-helix** | Yes | 2 (3+6) | −55.1 | 11.9 (−61.0 / −49.1) / 1.95 (−19.5 / −17.5) | −36.5 | −18.5 | 4.5 | **#1** / **#1** |
| 9XZG | P5: C-lobe αE/αG | No | 2 (3+6) | −43.0 | 0.1 (−43.0 / −42.9) / 1.69 (−17.0 / −15.3) | −26.8 | −16.1 | 4.8 | #2 / #2 |
| 9XZG | P2: N-lobe αC-helix | No | 2 (3+6) | −38.9 | 24.7 (−51.2 / −26.6) / 7.22 (−17.6 / −10.4) | −24.9 | −14.0 | 3.6 | #3 / #3 |
| 9XZG | P3: A-loop (Boltz ipTM 0.94) | No | 2 (3+6) | −30.2 | 14.5 (−23.0 / −37.5) / 2.70 (−14.7 / −12.0) | −16.9 | −13.3 | 5.1 | #4 / #4 |
| 9XZG | P1: G-loop (propagate #1) | No | 2 (3+6) | −8.5 | 9.5 (−13.2 / −3.7) / 0.11 (−10.6 / −10.5) | +2.1 | −10.6 | 11.7 | #5 / #5 |
| 10DW | **FPS09_C100** | Yes | 1 (5) | −38.8 | n = 1 (per-chain Zn)* | −12.7 | −26.1 | 4.3 | **#1** / #2 |
| 10DW | FPS01_C41 | No | 1 (5) | −33.8 | n = 1 | −10.4 | −23.3 | 5.3 | #2 / #3 |
| 10DW | FPS03_C133 | Yes | 1 (5) | −52.9 | n = 1 | −37.3 | −15.6 | 7.8 | #3 / **#1** |
| 10DW | FPS04_C252 | No | 1 (5) | −26.8 | n = 1 | −11.6 | −15.2 | 5.1 | #4 / #4 |
| 9NFR | **FPS02_C33** | Yes | 1 (5) | −31.6 | n = 1 | −19.6 | −12.0 | 3.5 | **#1** / #2 |
| 9NFR | FPS01_C43 | No | 1 (5) | −37.4 | n = 1 | −26.7 | −10.7 | 4.6 | #2 / **#1** |
| 9NFR | FPS03_C7 | No | 1 (5) | −28.8 | n = 1 | −19.0 | −9.8 | 2.2 | #3 / #3 |

**10DW $Zn^{2+}$ sensitivity control: misassigning KAT2A's two $Zn^{2+}$ ions to CRBN shifted $\Delta G_{ternary}$ by `239.1 kcal/mol` (FPS03: -291.9 → -52.9) and `250.5 kcal/mol` (FPS09: -289.4 → -38.8) while shifting FPS09 $\Delta G_{bridge}$ by only `0.40 kcal/mol` (-25.74 → -26.14), leaving #1 ranking unchanged. On 9XZG, mean replicate spread is `12.1 kcal/mol` for $\Delta G_{ternary}$ versus `2.73 kcal/mol` (median `1.95 kcal/mol`, 4.4× smaller) for $\Delta G_{bridge}$.*

## Extended Data Table 4 | 9XZG Cryo-EM equivalence, *in silico* alanine-scan ablations, and enantioselective pocket-recognition controls (n = 3 × 8 ns explicit-solvent MD)

| Arm | Starting Pose (n) | $\Delta G_{\text{0M}}$ (kcal/mol) | $\Delta\Delta G$ vs. WT | Welch $t$ ($p$) | $\Delta G_{\text{0.15M}}$ | $\Delta G_{\text{pp}}$ / $\Delta G_{\text{bridge}}$ | End DockQ |
|---|---|---|---|---|---|---|---|
| Cryo-EM 9XZG WT | Experimental (n = 2) | −48.6 ± 2.4 | −6.7 | −2.37 (0.15) | — | −31.2 / −17.3 | 0.783 |
| **BioEmu-2 WT + (3S)** | C01 fr4 (n = 3) | −41.8 ± 1.6 | 0.0 (ref) | — | −45.2 | −28.4 / −13.4 | 0.748 |
| BioEmu-2 ALK D1389A (*in silico*) | C01 fr4 (n = 3) | −39.5 ± 2.0 | +2.3 | +0.90 (0.42) | −41.4 | −26.7 / −12.8 | 0.742 |
| BioEmu-2 ALK Y1385A (*in silico*) | C01 fr4 (n = 3) | −36.5 ± 2.4 | +5.4 | +1.85 (0.15) | −40.2 | −26.9 / −9.6 | 0.733 |
| BioEmu-2 WT + NoGlue | C01 fr4, apo (n = 3) | −33.7 ± 3.7 | +8.1 | +2.03 (0.14) | −32.7 | −33.7 / 0.0 | 0.700 |
| **BioEmu-2 ALK R1382A (*in silico*)* | C01 fr4 (n = 3) | −26.3 ± 0.7 | +15.5 | +8.95 (0.0042) | −27.9 | −13.9 / −12.4 | 0.750 |
| BioEmu-2 WT + (3R) (C03) | C03 fr1 (n = 1) | −22.9 | +18.9 | — | — | −2.8 / −20.1 | 0.438 |
| Forced (3R) on 0.776* | C01 fr4 swap (n = 3) | −49.6 ± 2.1 | −7.8 | −2.93 (0.047) | −51.0 | −33.3 / −16.3 | 0.748 |

**Matched-pose enantioselectivity boundary control (SAR03b, non-crystallographic (3R) antipode verified 3D CIP R, contrasting with crystallographic (3S) A1CRM in 9XZG): single-trajectory endpoint MM/GBSA cancels internal glutarimide strain and binary CRBN-pocket affinity loss, proving enantioselective pocket recognition originates in BioEmu-2's generative stage (C03) while interfacial cooperativity originates in explicit-solvent MD. Note D1389A, Y1385A, and R1382A are computational alanine-scan ablations rather than experimental assays in Conery et al. [9] (who tested D1389W, Extended Data Fig. 4e–f).*

### Extended Data Table 5 | 3D kinome structural superposition audit of the ALK turn-helix degron (1372–1392) in the 9XZG CRBN frame

| Kinase (UniProt) | Matched Span | 3D Motif Cα RMSD (Å) | Core (RYQDP) | Core ID | Min BB–CRBN (Å) | Clashes (< 2.5 Å) | Min Tail–CRBN (Å) | Structural Verdict |
|---|---|---|---|---|---|---|---|---|
| **LTK** (P29376) | 766–786 | 0.34 | RYQDP | 5/5 | 3.57 | 0 | 7.76 | 3D Open & Motif-Compatible |
| NTRK1 (P04629) | 770–790 | 1.65 | RAQAP | 3/5 | 4.46 | 0 | 7.60 | Sterically Open / Motif-Incompatible (Y1385A/D1389A) |
| EGFR (P00533) | 957–977 | 1.51 | EKRDP | 2/5 | 3.53 | 0 | 4.17 | Sterically Open / Motif-Incompatible |
| ERBB4 (Q15303) | 963–983 | 1.49 | ERRDP | 2/5 | 3.65 | 0 | 4.16 | Sterically Open / Motif-Incompatible |
| RET (P07949) | 994–1014 | 2.39 | DKVKR | 0/5 | 3.05 | 0 | 3.05 | Sterically Open / Motif-Incompatible |
| ROS1 (P08922) | 2204–2224 | 2.34 | QLNFF | 0/5 | 1.49 | 5 | 0.87 | Steric Clash |
| MAP3K7 (O43318) | 273–293 | 2.53 | IHRYF | 0/5 | 0.69 | 8 | 7.04 | Steric Clash |
| INSR (P06213) | 1292–1312 | 3.39 | SHENK | 0/5 | 0.34 | 110 | 0.59 | Steric Clash |
| IGF1R (P08069) | 1268–1288 | 3.38 | SYENK | 1/5 | 0.34 | 117 | 3.24 | Steric Clash |
| PDGFRB (P09619) | 960–980 | 2.77 | YVEFL | 0/5 | 0.35 | 186 | 2.64 | Steric Clash |
| KIT (P10721) | 926–946 | 2.03 | YLCSP | 1/5 | 0.14 | 213 | 2.12 | Steric Clash |

## Data & Code Availability

The installable glueemu Python package, machine-compiled Source Data tables (Table1–Table4, Table_end_to_end_blind_pipeline, TableS1–TableS2, `source_data_master.json`), exact single-frame PoseBusters audit (`exact_single_frame_audit.json`), aligned 3D structural models, executed Jupyter notebook reproducing Figures 2–5 and Extended Data Figs. 1–2, PyMOL raytracing scripts (Figure 1), and OpenMM 8 + OpenFF 2.2 MD pipelines (66 calibration and clinical trajectories totaling 348 ns: 17 initial runs totaling 104 ns plus 49 newly executed multi-seed trajectories totaling 244 ns) are openly available at https://github.com/allkure/glueemu (MIT license). Experimental reference structures are publicly accessible via RCSB PDB under accession codes 8VL9, 8TZX, 9GGN, 9H59, 9NFR, 9W2F, 11MR, 23SR, 10DW, and 9XZG.

## Author Contributions

M.R. conceived the study, designed the benchmark and physics verification protocol, executed the analyses, and wrote the manuscript.

## Funding

This work received no external funding and was carried out by ALLKURE ETS, a non-profit organization.

## Competing Interests

The author declares no competing financial interests.

# Extended Data

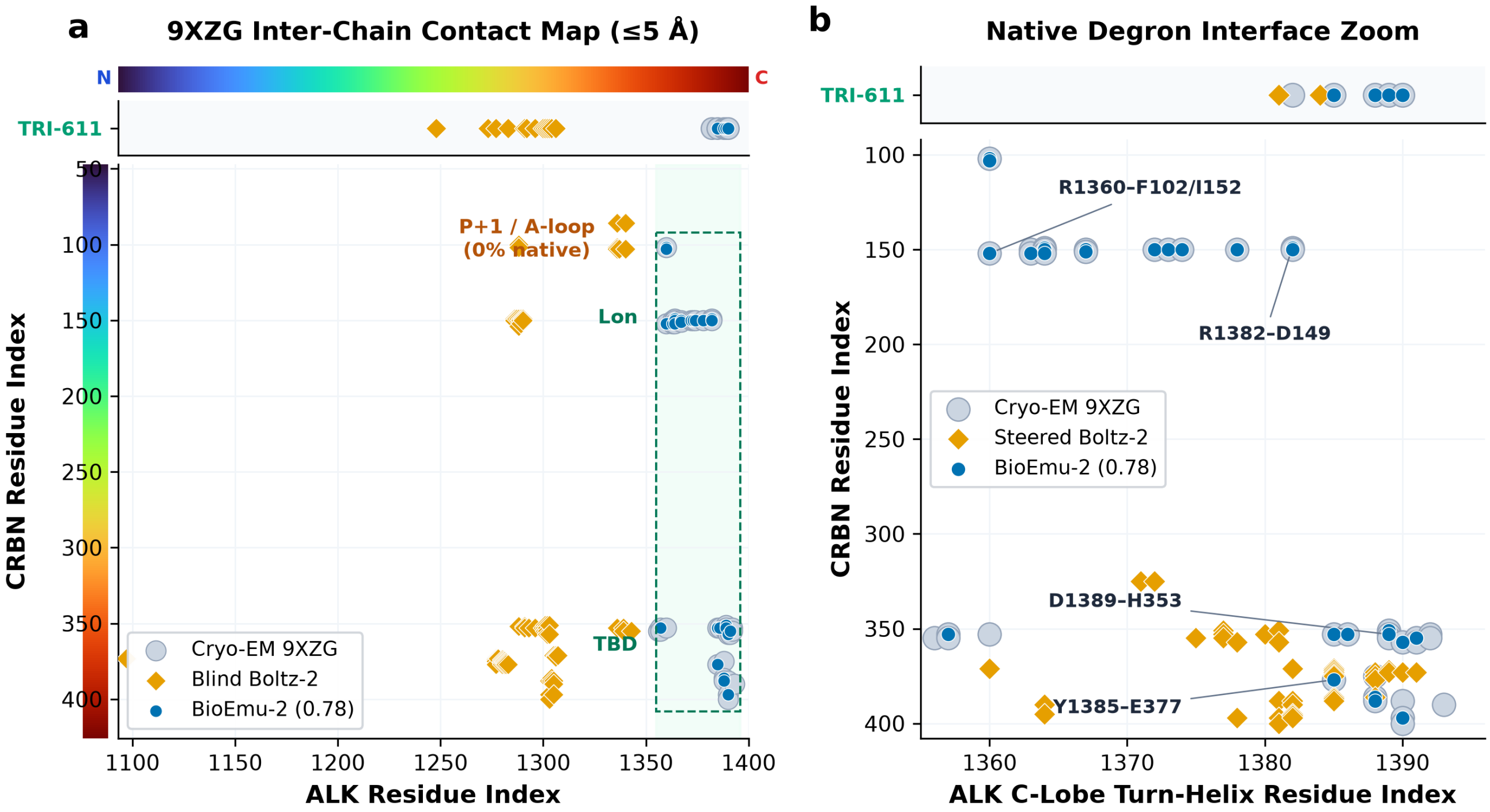

**Extended Data Figure 1 | Inter-chain and molecular-glue contact map of 9XZG (CRBN + TRI-611 vs. ALK).** Heavy-atom contacts (≤ 5.0 Å) comparing experimental cryo-EM 9XZG (gray circles, 37 PPI and 5 glue contacts) against Boltz-2 (amber diamonds) and zero-crystal BioEmu-2 (`C01 fr4/20`, DockQ = 0.776, blue circles). **a**, Full inter-chain map (ALK 1093–1400 vs. CRBN 47–426): blind Boltz-2 (ipTM = 0.92) misplaces all contacts onto the ALK P+1/A-loop (`0/37` native recall), whereas BioEmu-2 recovers both native CRBN Lon (100–155) and TBD (350–400) islands (`25/37` recall, 96.2% precision; `4/5` glue contacts at 100% precision). **b**, Zoom on the native ALK C-lobe turn-helix (1355–1396), contrasting BioEmu-2 against contact-steered Boltz-2 (`2/37` native recall).

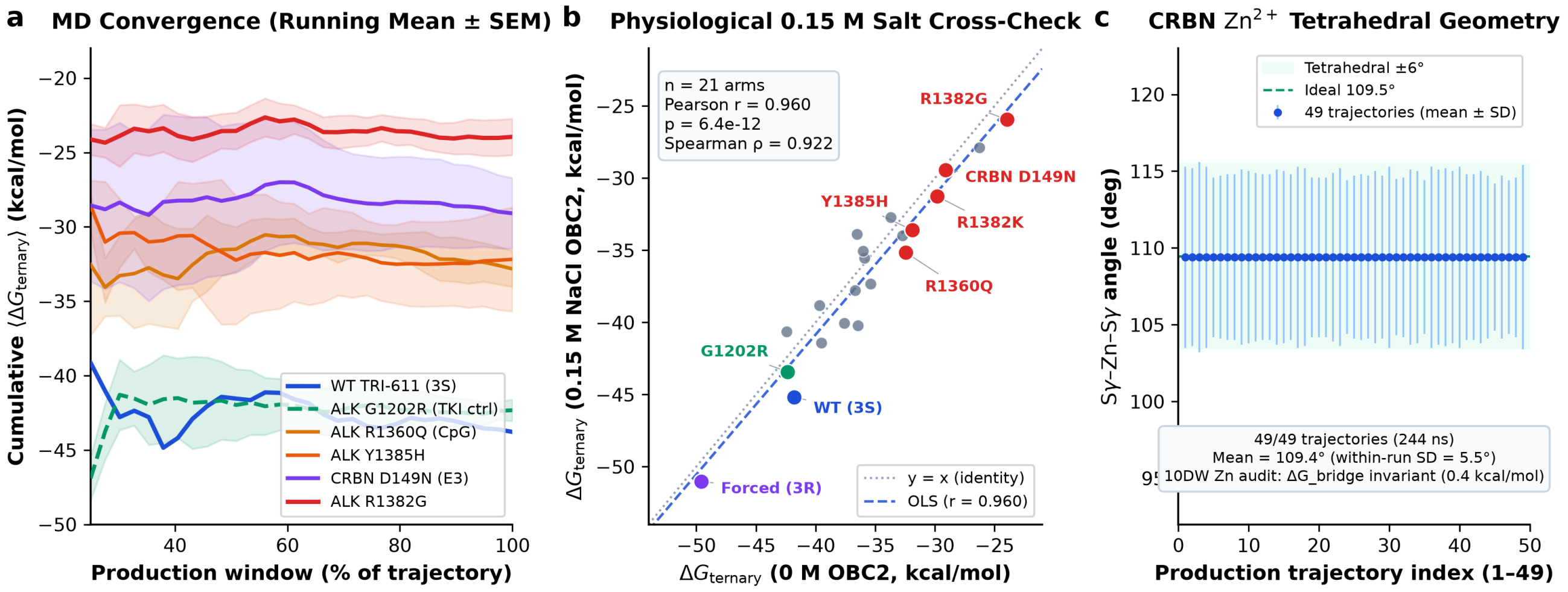

**Extended Data Figure 2 | Explicit-solvent MD convergence, 0.15 M Debye–Hückel scoring-function sensitivity check, and CRBN $Zn^{2+}$ tetrahedral audit (49 trajectories, 244 ns).** **a**, Cumulative running average of $\Delta G_{\text{ternary}}(t)$ across the production window (25%–100%; mean ± replicate SEM) for WT TRI-611 (3S), validated ALK G1202R (tracking WT), and primary Tier-1 escape variants (ALK R1360Q, ALK Y1385H, CRBN D149N, ALK R1382G). **b**, Zero-salt OBC2 GBSA versus physiological 0.15 M NaCl Debye–Hückel rescoring ($\kappa = 1.275\ \text{nm}^{-1}$) on the identical 30 snapshots per trajectory across all 21 simulated arms (Pearson $r = 0.960$, $p = 6.4 \times 10^{-12}$, Spearman $\rho = 0.922$; WT salt reference n = 1). **c**, Tetrahedral Sγ–Zn–Sγ coordination angle (mean ± within-run SD) across all 49 newly executed explicit-solvent trajectories (49/49 centered at 109.4°, within-run SD 5.5°, ideal 109.47° dashed line).